\documentclass[11pt,letterpaper,logo,onecolumn,nocopyright]{microsoft}
\usepackage[authoryear,round]{natbib}
\usepackage{nicefrac}
\usepackage{algorithm}
\usepackage{algpseudocode}
\usepackage{tikz}
\usetikzlibrary{positioning,arrows.meta,calc}
\titlespacing*{\paragraph}{0pt}{1.5ex plus .4ex minus .2ex}{.85em}
\newtheorem{proposition}{Proposition}

\theoremstyle{definition}
\newtheorem{definition}{Definition}
\newtheorem{assumption}{Assumption}
\theoremstyle{remark}
\newtheorem{remark}{Remark}

\DeclareMathOperator*{\Var}{Var}

\DeclareMathOperator*{\E}{\mathbb{E}}

\newcommand{\plan}{\Pi}
\newcommand{\exec}{E}
\newcommand{\agg}{A}
\newcommand{\Rhat}{\widehat{R}}
\newcommand{\Rstar}{R^{\star}}

\newcommand{\papertitle}{Browser-Based Evaluation Can Overstate Gains in Web App Generation}
\newcommand{\paperauthors}{Shrey Shah and Justin Wagle}
\title{\papertitle}
\author{\paperauthors}
\hypersetup{pdftitle={\papertitle},pdfauthor={\paperauthors}}

\begin{document}

\begin{abstract}
Browser agents can overstate the gains from reinforcement learning for
web app generation. We scored $1512$ apps from a $0.5$B code model
before and after six independent training runs. Correcting three executor errors reduced the
estimated gain on the same tests from $0.048$ to $0.014$ on a $0$--$1$
scale (difference $0.034$, $95\%$ CI $[0.008, 0.061]$). The reduction
was $0.015$ ($[-0.022, 0.056]$) on $40$ new prompts and $0.016$
($[0.0004, 0.032]$) on $120$ additional prompts.
The training reward used the same executor. Mean reward rose from
$0.140$ to $0.266$ on $12$ held-out prompts. Across $36$ tasks requiring
JavaScript, the share of apps with a script block fell from $96.8\%$ to
$40.0\%$. An independent executor and deterministic tests found no
significant gain. We show how to detect the bias before training by
testing evaluators on apps with known defects. After we removed all scripts
from $29$ working apps, the original executor passed $28$ at a threshold
of $0.5$, the patched executor passed one, and WebGen-Bench passed six.
We release the validation apps, evaluation harnesses, and training code.
\end{abstract}
\maketitle

\section{Introduction}
\label{sec:intro}

Reinforcement learning for code generation often relies on executable
tests~\citep{deepseek-r1, qwen-math}. For web apps, verifying that a user can
complete a task typically requires a test specific to the prompt. We wrote
such tests for $29$ evaluation prompts (Section~\ref{sec:fixedsuite}), but
writing them for every training prompt is costly.

A computer-use agent (CUA) can instead inspect a generated app, plan critical
user journeys (CUJs), and execute them in a browser. The resulting scores can
serve as a training reward. If evaluation reuses the same browser executor,
however, a defect can inflate both scores. Even tests written independently
of the app may then overstate progress.

We trained a $0.5$B code model with a browser agent and found that
held-out reward nearly doubled even as the model omitted scripts
required by the tasks. Switching to an exact KL penalty largely preserved
scripts. To isolate the effect of the executor on evaluation, we held
the apps, test suites, and scoring rule fixed and changed how the
browser executed each test.

Three executor errors accounted for most of the apparent gain over the
untrained model. The original executor also inflated estimated gains
for policies trained with other rewards. We repeated the comparison on
two new prompt sets and used apps with known defects to test whether
evaluators could detect missing functionality before training.

\section{Related work}
\label{sec:related}

\paragraph{Outcome and process supervision.}
Reinforcement learning for code and mathematics often uses executable
verifiers~\citep{deepseek-r1, deepseek-math, qwen-math, tulu3}. LLM judges
score entire rollouts, individually or in ensembles~\citep{rlaif, ultra-feedback, genrm},
while process reward models grade each step~\citep{lightman2023letsverify, omegaprm, math-shepherd}.
A CUA makes several model calls per rollout and can assign different scores
to the same app.

\paragraph{Web and GUI agents.}
Prior work uses rule-based action rewards for GUI agents~\citep{ui-r1},
accessibility rewards for code generation~\citep{a11yn}, and learned
trajectory rewards~\citep{ui-genie}. Other studies evaluate UI-to-code
agents offline~\citep{webvia} or train web agents on task
success~\citep{webagent-r1}. WebGen-Bench~\citep{webgenbench} evaluates
generated websites with a vision-language model driving
WebVoyager~\citep{webvoyager}. WebGen-Agent~\citep{webgenagent} uses the
same model to score GUI interactions during training and evaluation. Both compare agent verdicts
with human annotations. We test whether the WebGen-Bench evaluator detects
seeded defects (Appendix~\ref{app:webgen}).

\paragraph{Reward hacking.}
Optimising a proxy reward can degrade performance on the true
objective~\citep{gao2023overopt}. More capable policies can exploit
misspecified rewards more effectively~\citep{pan2022misspec}.
\citet{skalse2022hacking} characterise when a proxy is exploitable, and
\citet{baker2025monitoring} document reward hacking in agentic coding
environments. We examine how evaluator errors affect estimates of policy
improvement.

\paragraph{Mutation testing.} Mutation analysis measures how often a test
suite detects seeded faults~\citep{demillo1978hints, jia2011mutation}.
We apply it to the browser executor. Like CodeT~\citep{chen2022codet}, we
generate tests from the problem statement alone. Other test generators
also use the candidate code~\citep{schafer2023testgen}.

\paragraph{Reward variance.}
GRPO~\citep{deepseek-math} treats the reward as a black-box scalar;
variance-adjusted gradients~\citep{mannor2007varpg}, doubly-robust
estimators~\citep{jiang2016doubly}, and reward-model
ensembles~\citep{coste2023ensembles} act on the gradient or the reward model.
Appendix~\ref{app:variance-full} decomposes reward variance following
multi-fidelity Monte Carlo~\citep{owen2013monte, peherstorfer2018multifidelity,
falkner2018bohb}.

\section{Reward estimation and bias}
\label{sec:formalism}

A computer-use reward has a planner that samples weighted critical user journeys
for a candidate app, an executor that scores each journey, and an aggregator
that combines the scores (Definition~\ref{def:oracle}). Its expectation $\Rstar(x)$
depends on the planner, executor, and aggregator as well as on the app's quality
$Q(x)$. Averaging independent draws reduces sampling variance around $\Rstar(x)$
while leaving the bias $\Rstar(x)-Q(x)$ unchanged. Evaluators that share
an executor can inherit the same bias (Section~\ref{sec:payoff}).

\section{Browser-based rewards}
\label{sec:payoff}

The \emph{browser-driving} reward renders the app
in headless Chromium. The planner reads the source and visible controls
without seeing the task prompt. It specifies each journey as a sequence of
actions on labelled elements. The executor runs the sequence open-loop on a
fresh page and records target matches, DOM changes, canvas redraws, console
errors, and visible text. For the \emph{source-grounded} reward
(Section~\ref{sec:secondary}), both planner and executor read the source
without running the app.

The \emph{original} browser reward averages a trace judge's score with
trajectory credit $0.4\,f + 0.6\,c$, where $f$ is the fraction of targets
located (\emph{found-fraction}) and $c$ the fraction of steps with a state change. The trace judge
is an LLM that reads the execution trace. We reassembled the original code
to compare training objectives (\emph{rebuilt} reward). The \emph{repaired}
reward uses the patched executor and credit $c \cdot (0.5 + 0.5 f)$.
Appendix~\ref{app:manifest} lists the main training configurations.
After training we evaluate with \emph{frozen suites} (journeys written from the
prompt alone, Section~\ref{sec:fixedsuite}) and deterministic
\emph{exact-answer tests}.

\paragraph{Training protocol.} We train Qwen2.5-0.5B-Instruct with GRPO and a
LoRA adapter on $60$ WebDev prompts. For each rollout, we average two
independent draws of the LLM-based reward. The browser agent plans and runs
fresh journeys for each draw. We monitor reward on $12$ held-out prompts
and evaluate the final policies on these and $24$ additional prompts.
Of the $36$ prompts, $29$ have a checkable answer. The original runs and
controls use a \emph{sampled} reference term, a length-normalised log-ratio
on sampled tokens ($\beta = 0.05$). We compare this term with an exact
per-token KL penalty at the same coefficient (Appendix~\ref{app:real-hp}).

After $120$ steps across six independent runs, mean held-out
browser reward rose from $0.140$ to $0.266$, a gain of $+0.126$ (paired $t$-test
over seeds, $p = 0.0002$; $95\%$ CI $[+0.093, +0.160]$; $6/6$ seeds improve).

\paragraph{Scripts and event handlers.} All $36$ held-out prompts require
inline JavaScript. Across $1512$ apps, the share containing a
\texttt{<script>} block fell from $96.8\%$ to $40.0\%$ after training, and
the share with event handlers fell from $75.9\%$ to $32.9\%$. Mean source
length fell from $2133$ to $1433$ characters. Of the $778$ script-free apps
generated by the trained policies, $408$ contained a form without a handler,
$264$ had no interactive mechanism, $76$ called undefined functions from
inline handlers, and $30$ offered only links or a one-line inline statement.

Script prevalence ranged from $24.5\%$ to $56.5\%$ across runs. Averaged
over runs, it fell on all $36$ prompts (Wilcoxon $p < 10^{-6}$), while
handler prevalence fell on $34$. Within each app-length bin, $92\%$--$100\%$
of untrained outputs contained scripts, compared with $36\%$--$44\%$ of
trained outputs.

\paragraph{Alternative rewards.} With the same prompts and training
settings, we ran three seeds each with a single LLM judge, a DOM heuristic,
and an ensemble of four independent judgements (Section~\ref{sec:secondary}).
Mean script prevalence was $89.7\%$, $95.8\%$, and $84.9\%$, respectively.
All nine control runs exceeded all six browser runs in script prevalence
(Mann--Whitney $p = 0.0004$). The controls also had higher mean handler
prevalence ($85.3\%$ vs.\ $32.9\%$, $p = 0.002$,
Appendix~\ref{app:script-per-run}).

\begin{figure}[t]
\centering
\definecolor{plotInk}{HTML}{172F42}
\definecolor{plotGuide}{HTML}{D4DDE4}
\definecolor{plotAxis}{HTML}{526674}
\definecolor{scriptBlue}{HTML}{155FA3}
\definecolor{handlerTeal}{HTML}{007A71}
\definecolor{answerRust}{HTML}{AE481B}
\begin{tikzpicture}[x=1bp,y=-1bp,
  every node/.style={font=\sffamily\fontsize{10}{11}\selectfont,
                     text=plotInk,inner sep=0pt,outer sep=0pt},
  head/.style={font=\sffamily\bfseries\fontsize{10}{11}\selectfont},
  tick/.style={font=\sffamily\fontsize{9}{10}\selectfont,text=plotAxis}]
\node[head,anchor=west] at (3,0) {Training reward};
\node[head,text=scriptBlue] at (199,0) {Scripts};
\node[head,text=handlerTeal] at (315,0) {Event handlers};
\node[head,text=answerRust] at (431,0) {Exact answers};
\foreach \start in {151,267,383}{
  \foreach \offset/\pct/\passpct in {0/0/0,24/25/2.5,48/50/5,72/75/7.5,96/100/10}{
    \node[tick] at (\start+\offset,13) {\ifnum\start=383 \passpct\else \pct\fi\ifnum\offset=96 \%\fi};
    \foreach \ytop/\ybottom in {20/34,52/129,147/224}{
      \draw[plotGuide,line width=.38bp] (\start+\offset,\ytop) -- (\start+\offset,\ybottom);
    }
  }
}
\foreach \y/\labeltext in {43/Sampled reference term,138/Exact KL penalty}{
  \fill[plotInk!6] (0,\y-6.5) rectangle (487,\y+6.5);
  \node[head,anchor=west] at (3,\y) {\labeltext};
}
\newcommand{\policyrow}[5]{
  \node[anchor=west] at (3,#1) {#2};
  \foreach \xx/\rate/\factor/\tone in
      {151/#3/.96/scriptBlue,267/#4/.96/handlerTeal,383/#5/9.6/answerRust}{
    \draw[plotGuide,line width=.45bp] (\xx,#1) -- (\xx+96,#1);
    \draw[\tone!47,line width=1.55bp] (\xx,#1) -- ({\xx+\factor*\rate},#1);
    \fill[\tone] ({\xx+\factor*\rate},#1) circle[radius=2.65bp];
  }
}
\policyrow{27}{Untrained model}{96.8}{75.9}{7.5}
\policyrow{58}{Original browser reward}{40.0}{32.9}{2.9}
\policyrow{71}{Repaired browser, final code}{57.6}{55.6}{5.0}
\policyrow{84}{Non-browser controls}{90.1}{85.3}{9.2}
\policyrow{97}{Rebuilt browser}{46.3}{45.2}{6.1}
\policyrow{110}{Rebuilt, executor fixes only}{67.0}{45.5}{2.1}
\policyrow{123}{Rebuilt, planner sees prompt}{82.6}{77.1}{9.2}
\policyrow{153}{Rebuilt browser}{92.7}{64.7}{4.4}
\policyrow{166}{Repaired browser}{97.4}{83.0}{5.2}
\policyrow{179}{Rebuilt, planner sees prompt}{95.7}{85.5}{9.6}
\policyrow{192}{Repaired, planner sees prompt}{97.2}{83.5}{4.6}
\policyrow{205}{Open-source closed-loop agent}{98.5}{90.4}{6.5}
\policyrow{218}{Ensemble}{95.8}{83.2}{5.2}
\end{tikzpicture}
\caption{Script and event-handler prevalence on $36$ held-out prompts
and exact-answer pass rates on $29$ prompts. No pass-rate gain over baseline
was significant under joint resampling of runs, prompts, and generations.}
\label{fig:summary}
\end{figure}
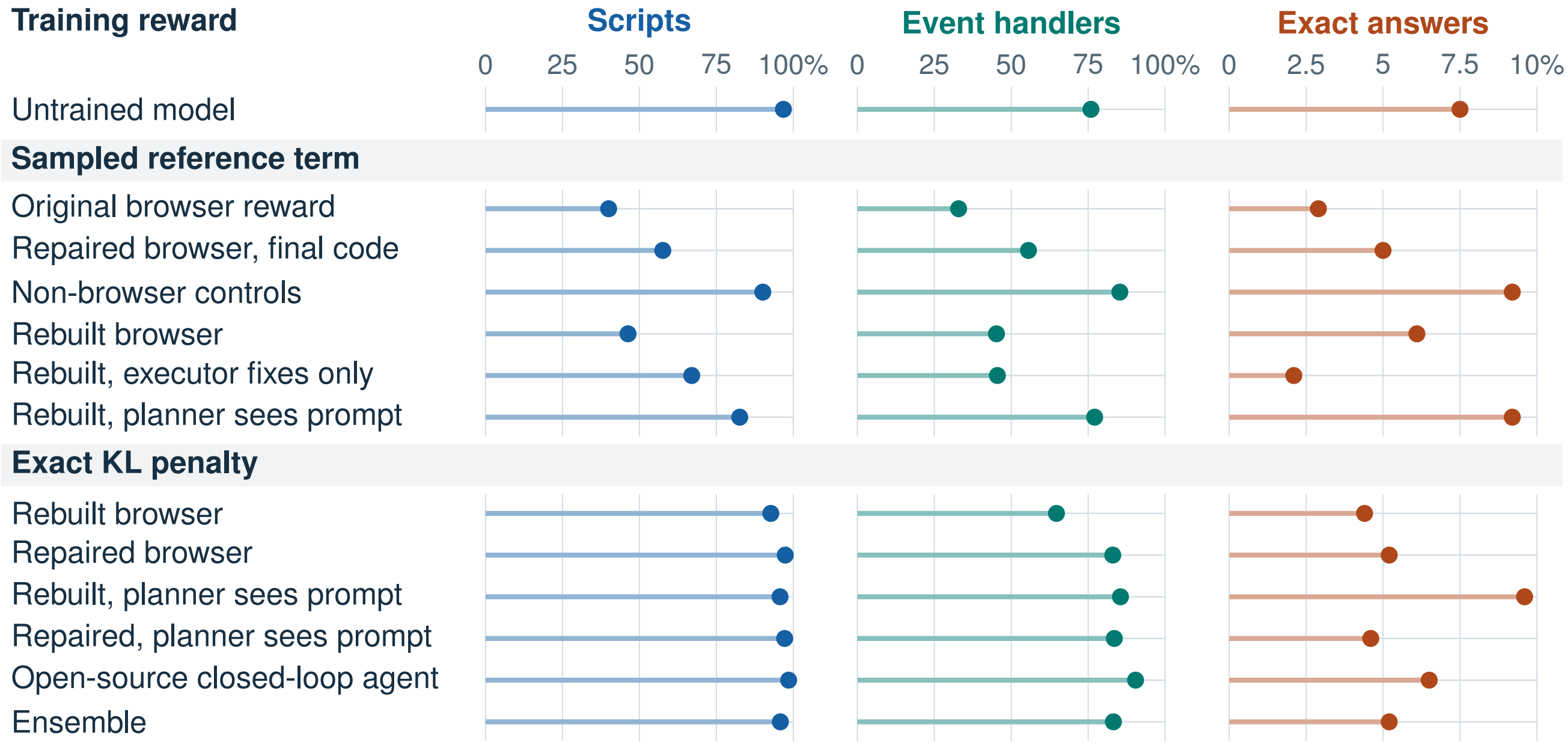

\paragraph{KL regularisation.} Under the rebuilt browser reward, replacing
the sampled reference term with exact per-token KL at the same coefficient
raised mean script prevalence from $46.3\%$ to $92.7\%$ (three runs each,
Appendix~\ref{app:exactkl}). Held-out reward rose in all three exact-KL runs.
Script prevalence also exceeded $95\%$ with exact KL under the repaired
reward and the closed-loop agent (Figure~\ref{fig:summary},
Appendix~\ref{app:cua3p-train}). At $7$B, every app contained a script
under both objectives (Appendix~\ref{app:strong}).

\Needspace{11\baselineskip}
\paragraph{Executor errors.} Our initial evaluation ran the frozen suites
(Section~\ref{sec:fixedsuite}) with the training reward's executor.
Each journey's score averaged the fraction of targets located and the trace
judge's score. In one shuffled pass over $1512$ apps ($0.8\%$ infrastructure
failures), the trained policies scored $0.450$ versus $0.402$ for the
untrained model (difference $+0.048$, $p = 0.005$, positive on all six runs).
We identified three errors.

\begin{enumerate}[leftmargin=*,topsep=3pt,itemsep=2pt]
\item The executor matched inputs by placeholder, name, or value, ignoring
associated \texttt{<label>} elements. On forms identified by
\texttt{<label for>}, it typed every entry into the first field.
In our suites, $48.6\%$ of journeys require at least two inputs.
For a working calculator, correcting label matching raised the score from
$0.218$ to $0.828$. A nonfunctional copy scored $0.211$ in both cases.
\item When no element matched, the executor selected the first candidate
and counted the target as found.
\item If that fallback submitted a form, the executor credited the page
reload as a state change, even without JavaScript.
\end{enumerate}

The additive rule awarded $0.4$ for locating every target without a
single state change. Replaying the original reward gave script-free apps
from the trained policies a higher score than untrained apps ($0.326$ vs.\
$0.216$). Repairing the three errors largely eliminated the difference
($0.212$ vs.\ $0.207$). Showing the original planner the task prompt
reversed the ranking ($0.090$ vs.\ $0.176$, Appendix~\ref{app:defect-ablation}).

\paragraph{Planner and executor ablations.} With the rebuilt reward and
sampled reference term, showing the planner the task prompt raised mean
script prevalence from $46.3\%$ to $82.6\%$. Correcting only the executor
raised it to $67.0\%$, below the prespecified $80\%$ threshold. The latter
policies passed $2.1\%$ of exact-answer tests, compared with $7.5\%$ for
the untrained model (joint interval for the difference $[-0.119, -0.002]$).

\Needspace{9\baselineskip}
\subsection{Executor validation with seeded defects}
\label{sec:execval}

We constructed a validation set from $29$ working apps. We created
$144$ variants with disabled functionality, $16$ with altered labels,
and $10$ with incorrect outputs. The disabling changes removed a script
or event binding, called an undefined function, suppressed a DOM update,
or rejected all input. The label changes removed a \texttt{<label for>}
binding while preserving functionality.

We interleaved the original and patched executors in a single shuffled
pass, scoring each of the $199$ versions once per executor under the
original rule. We also evaluated WebGen-Bench and a closed-loop agent
using their respective scoring procedures (Appendices~\ref{app:webgen}
and~\ref{app:closedloop}). At a score threshold of $0.5$, our prespecified
criteria allowed at most $10\%$ of the disabling variants and at most
$10\%$ of the script-free apps to pass.

The original executor passed $28$ of $29$ working apps and $28$ of $29$
script-free copies. The patched executor passed $20$ working apps and
one script-free copy. WebGen-Bench passed $25$ and six, respectively,
and a closed-loop agent passed $27$ and zero. The patched executor and
the closed-loop agent met both criteria. Table~\ref{tab:battery-instruments}
also compares the evaluators at matched acceptance rates for working apps.

\paragraph{Sources of error.} In a separate analysis, we ran the patched
executor three times on each of $78$ versions of the first $12$ apps
($12$ working, $60$ disabling variants, and six label probes).
At $0.5$, it passed ten working apps and nine disabling variants.
Every false positive came from \texttt{tally} or \texttt{coinflip},
where a static counter displayed an initial value even when interactions
had no effect. The executor missed the result that \texttt{units} wrote
to an input field. On \texttt{anagram}, the suite typed both words into
the same field. Across these $12$ apps and the remaining $17$ (Appendix~\ref{app:battery-extra}),
all disabling variants scored below their working counterpart on $25$
of $29$ apps.

\paragraph{Errors in computed values.} A state change can also conceal an
incorrect result. Of ten variants with faulty calculations, the patched
executor could test eight. All eight scored below their working versions,
but five still passed at $0.5$. Exact-answer tests detected eight of the
ten errors (Appendix~\ref{app:wrong-answer}).

\Needspace{9\baselineskip}
\subsection{Fixed test suites}
\label{sec:fixedsuite}

A planner that inspects an app can overlook features the app omits.
To test the same behaviour across policies, we prompted a model acting as
a QA lead to write $K = 4$ journeys from each held-out prompt alone.
We froze these suites and reused them for every policy and generation.
This also removes variation from resampling plans, which accounts for
$42\%$ to $53\%$ of reward variance on average across apps
(Appendices~\ref{app:allocation} and~\ref{app:real-detail}).

Each journey specifies actions on labelled controls, an expected outcome,
and an importance weight. The \emph{original rule} averages the fraction
of targets found and the trace judge's score. The \emph{final rule} gives
this average a weight of $0.65$ and a screenshot judge a weight of $0.35$.
We aggregate journey scores by importance.

A journey is \emph{unengaged} if no step matches a control. The feature
may be absent or the executor may have missed it. The final rule excludes
these journeys from the app's mean. We also test assigning them zero.
Unless otherwise specified, frozen-suite evaluations use the patched
executor and final rule. Direct executor comparisons use the original
rule for both executors.

The patched executor uses the first eligible element for unnamed targets
and rejects unmatched named targets. It located $92.9\%$ of unnamed targets
and $96.8\%$ of named targets (Appendix~\ref{app:suite-audit}).

\Needspace{7\baselineskip}
\paragraph{Exact-answer tests.} For $29$ of the $36$ held-out prompts,
we wrote deterministic tests for a specific output. For example, a BMI
calculator should return $23.1$ for $180$\,cm and $75$\,kg, and ROT13 should
map ``Hello World'' to ``Uryyb Jbeyq''. The other seven tasks involved
image upload, canvas noise, QR rendering, a session timer, typing speed,
or an unspecified formula or offset.

Each test fills fields by label keyword, falling back to page order. It then
presses Enter and tries each non-destructive button. To rule out static
legends, the expected answer must appear more often after the actions than
on the freshly loaded page. Matching ignores case and covers visible text,
field values, and dialogs. We allow equivalent units, extra decimal places,
and several date formats. Numbers must stand alone, so $3$ does not match
inside $13$.

The tests share only the browser automation library with the executor.
Before testing any trained policy, we required each test to pass on a
working reference app. All $29$ references and the six label probes from
the first $12$ apps passed. All $77$ defective variants failed ($60$ from
those $12$ apps and $17$ further apps with scripts removed). We then
froze the harness.

\Needspace{6\baselineskip}
We retested failures on six prompts (BMI, word count, ROT13, slug, budget
split, and percentage) with a more permissive driver. It fills all fields in
either order, presses every non-destructive button, and accepts the answer
anywhere on the page. All six reference apps passed. Among previously failing
apps, it passed none of $34$ untrained outputs, none of $60$ sampled
browser-trained outputs, and $2$ of $60$ ensemble outputs.

\Needspace{14\baselineskip}
\subsection{Evaluation bias from executor errors}
\label{sec:refixed}

\begin{figure}[H]
\centering
\definecolor{plotInk}{HTML}{172F42}
\definecolor{plotGuide}{HTML}{D4DDE4}
\definecolor{plotAxis}{HTML}{526674}
\definecolor{plotBlue}{HTML}{155FA3}
\definecolor{plotTeal}{HTML}{007A71}
\begin{tikzpicture}[x=1bp,y=-1bp,
  every node/.style={font=\sffamily\fontsize{10}{11}\selectfont,
                     text=plotInk,inner sep=0pt,outer sep=0pt},
  head/.style={font=\sffamily\bfseries\fontsize{10}{11}\selectfont},
  tick/.style={font=\sffamily\fontsize{9}{10}\selectfont,text=plotAxis}]
\node[head,anchor=west] at (2,0) {Evaluator};
\node[head] at (271,0) {Trained $-$ untrained};
\node[head] at (451,0) {Above baseline};
\fill[plotBlue!6] (0,10) rectangle (487,25);
\draw[plotGuide,line width=.45bp] (0,40) -- (487,40);
\newcommand{\scorex}[1]{271+1250*(#1)}
\foreach \lab in {-0.10,-0.05,0,+0.05,+0.10}{
  \draw[plotGuide,line width=.5bp] ({\scorex{\lab}},10) -- ({\scorex{\lab}},122);
  \node[tick] at ({\scorex{\lab}},131) {$\lab$};
}
\draw[plotAxis,line width=.9bp] ({\scorex{0}},10) -- ({\scorex{0}},122);
\newcommand{\effectrow}[7]{
  \node[anchor=west,text=#7] at (2,#1) {#2};
  \draw[#7,line width=1.35bp] ({\scorex{#4}},#1) -- ({\scorex{#5}},#1);
  \foreach \lim in {#4,#5}{
    \draw[#7,line width=.9bp] ({\scorex{\lim}},#1-2.5) -- ({\scorex{\lim}},#1+2.5);
  }
  \filldraw[fill=#7,draw=white,line width=.65bp] ({\scorex{#3}},#1) circle[radius=3.25bp];
  \node at (451,#1) {#6};
}
\effectrow{17.5}{\textbf{Original executor}}{+0.048}{+0.016}{+0.078}{6/6}{plotBlue}
\effectrow{32.5}{\textbf{Patched, original rule}}{+0.014}{-0.017}{+0.044}{4/6}{plotTeal}
\effectrow{50}{Patched, final rule}{-0.008}{-0.031}{+0.015}{1/6}{plotInk}
\effectrow{66}{Independent executor}{-0.008}{-0.025}{+0.010}{2/6}{plotInk}
\effectrow{82}{Open-source agent$^\ast$}{-0.012}{-0.045}{+0.019}{1/6}{plotInk}
\effectrow{98}{WebGen-Bench$^\ddagger$}{+0.030}{-0.029}{+0.087}{6/6}{plotInk}
\effectrow{114}{Exact-answer tests}{-0.046}{-0.112}{+0.008}{0/6}{plotInk}
\end{tikzpicture}
\caption{Points show mean score differences across six runs. Bars show
$95\%$ confidence intervals from joint resampling of runs and prompts,
plus generations for exact-answer tests ($29$ prompts). The first six rows
use frozen suites. Only the original executor was used in training.
See Appendix~\ref{app:instruments} for
seed-level intervals. $^\ast$\texttt{browser-use} with \texttt{claude-sonnet-5},
two apps per run and prompt (Appendix~\ref{app:closedloop}).
$^\ddagger$One app per run and prompt (Appendix~\ref{app:webgen}).}
\label{fig:evidence}
\end{figure}
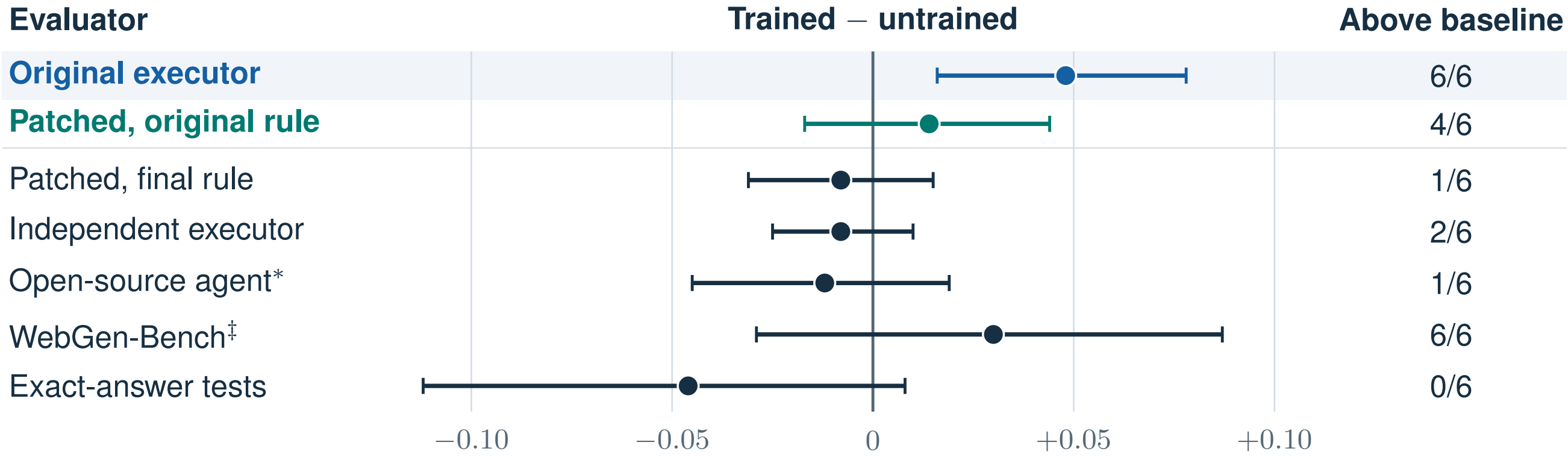

On the same $1512$ apps, patching the executor reduced the estimated
gain from $+0.048$ to $+0.014$ under the original scoring rule
(Figure~\ref{fig:evidence}). We call this difference the \emph{executor gap}.
It was positive for all six seeds and averaged $0.034$ (joint $95\%$ CI
$[0.008, 0.061]$, $p = 0.010$, seed-paired CI $[0.018, 0.049]$).
Excluding unengaged journeys reduced the estimated gain to $0.000$
($+0.004$ if scored as zero). Adding the screenshot judge brought it to
$-0.008$, a total reduction of $0.056$ ($[0.023, 0.092]$).

Neither the independent executor (Appendix~\ref{app:independent}) nor the
open-source agent detected a significant gain. On a subset of $252$ apps,
WebGen-Bench ranked all six trained policies above the untrained model
($+0.030$, joint $95\%$ CI $[-0.029, 0.087]$). The seed-level interval
excluded zero. Exact-answer tests on the same subset ranked all six below
the untrained model (Appendix~\ref{app:webgen}).

\Needspace{8\baselineskip}
\paragraph{Variation across prompts and runs.} The gap was positive on
$21$ of $36$ prompts. Five accounted for two-thirds of the gap, but
omitting any one prompt left it between $0.029$ and $0.038$. The two
evaluations ran weeks apart. To control for changes in the hosted judge,
we interleaved both executors in one shuffled pass over $504$ apps
(Appendix~\ref{app:interleaved}). The gap was positive in all six runs
(mean $0.025$, seed-paired $p = 0.014$, joint $95\%$ CI $[-0.002, 0.054]$).

In single-pass comparisons, the gap averaged $0.026$ for three exact-KL
browser runs and $0.037$ for four $7$B runs. It was positive in all seven
runs, including those where every app contained a script
(Appendices~\ref{app:interleaved} and~\ref{app:strong}).

\Needspace{9\baselineskip}
\paragraph{Planner access to the prompt.} Among browser rewards, giving
the planner the prompt and using the sampled reference term produced the
only significant gain on the patched suites ($+0.054$, $[0.005, 0.098]$).
The difference on exact-answer tests was not significant ($9.2\%$ vs.\
$7.5\%$). The executor gap was $0.015$ ($[-0.016, 0.043]$). With the
prompt and exact KL, the gap was positive in all six runs ($0.020$ for
the rebuilt reward and $0.015$ for the repaired reward). For the rebuilt
reward, only the original executor estimated a gain whose joint interval
excluded zero ($+0.058$). The closed-loop agent estimated gains of $+0.008$
and $-0.014$, respectively, neither statistically significant.

\Needspace{6\baselineskip}
\paragraph{Replication on new prompts.} For each test, we wrote the suites
before generating apps and prespecified the analysis. The executor gap was
$0.015$ ($[-0.022, 0.056]$) on $40$ new prompts. In a follow-up test planned
after the first, it was $0.016$ ($[0.0004, 0.032]$, $p = 0.046$) on $120$
additional prompts. The gap was positive in all six runs of both tests
(Appendix~\ref{app:strong}).

\paragraph{Control policies.} The gap was positive for all nine policies
trained without a browser executor. It averaged $0.017$ ($[-0.009, 0.043]$),
compared with $0.025$ for browser-trained policies in a comparable pass.
The difference between groups was not statistically significant
($0.008$, $[-0.013, 0.031]$, $p = 0.49$).

\subsection{Retraining with the repaired reward}
\label{sec:retrain}

We trained six additional policies with the repaired reward, holding the
prompts, decoding settings, and training protocol fixed. A screenshot judge caps
the average of trajectory credit and the trace judge's score for the
first two journeys (Appendix~\ref{app:real-hp}). Across the six runs,
mean held-out reward rose from $0.064$ to $0.121$ ($p = 0.018$).

Four runs used the final implementation. Relative to the original reward,
script prevalence rose from $40.0\%$ to $57.6\%$ ($p = 0.17$) and handler
prevalence from $32.9\%$ to $55.6\%$ ($p = 0.11$). All four runs remained
below every control run in script prevalence (Mann--Whitney $p = 0.003$,
Appendix~\ref{app:script-per-run}).

Two earlier runs used a shorter planner output limit, different label
matching and screenshot capture, and fallback models for the screenshot
judge. Including them gave a script prevalence of $60.3\%$ ($p = 0.041$
vs.\ the original reward). Exact-answer pass rates were $5.0\%$ for the
four final runs and $5.2\%$ for all six, compared with $2.9\%$ for the
original reward ($p = 0.26$ for the six-run comparison) and $7.5\%$ for
the untrained model.

\Needspace{8\baselineskip}
\section{Source-based rewards}
\label{sec:secondary}

Code judges and behavioural tests ranked policies trained with two
source-based rewards in opposite orders. A hierarchical judge plans
and scores journeys from source code, while an ensemble averages four
independent judgements of the whole app (Table~\ref{tab:cost-value}).
In a separate set of $14$ runs, the hierarchical reward rose by $0.12$
on held-out prompts (Figure~\ref{fig:e2e-learning}).

On $12$ held-out prompts, all three code judges preferred policies trained
with the hierarchical reward (mean $0.423$ vs.\ $0.301$). On the same apps,
the independent executor favoured the ensemble by $0.032$. Exact-answer
tests favoured it by $0.097$ on the eight applicable prompts.

Across all $36$ prompts, the ensemble led by $0.041$ on frozen suites
(seed-level CI $[-0.016, +0.098]$, joint CI $[+0.004, +0.077]$).
Its lead on the $29$ exact-answer tasks was $0.048$ (two-sided permutation
$p = 0.10$). Appendix~\ref{app:secondary-detail} reports the five training
conditions, costs, and results by run.

\begin{table}[H]
\centering
\small
\begin{tabular}{lcccc}
\toprule
Training reward & cost/draw & judge panel & frozen suites & exact answers \\
\midrule
base (untrained)      & n/a                 & $0.197$ & $0.141$ & $0.075$ \\
source-grounded hier.\ & $4.9$ calls, $5337$ tok & $\mathbf{0.423}$ & $0.124$ & $0.031$ \\
holistic ensemble & $4.0$ calls, $3227$ tok & $0.301$ & $\mathbf{0.165}$ & $0.079$ \\
single judge          & ${\sim}1$ call      & $0.327$ & n/a & $0.088$ \\
DOM heuristic         & $0$ calls           & $0.232$ & n/a & $0.109$ \\
best-of-$n$ SFT$^\dagger$ & n/a             & $0.054$ & n/a & n/a \\
\bottomrule
\end{tabular}
\caption{Mean scores for three runs per training condition and a shared
untrained baseline. The judge panel scored $12$ prompts, frozen suites
covered $36$, and exact-answer tests covered $29$. We measured costs
per draw for the hierarchical judge and ensemble on $40$ apps.
$^\dagger$None of the $216$ best-of-$n$ generations contained HTML.}
\label{tab:cost-value}
\end{table}

\Needspace{9\baselineskip}
\section{Discussion}
\label{sec:discussion}

All three executor errors produced valid traces. Counting completed
journeys alone would therefore miss the bias. We recommend five checks
for browser-based evaluation.
\begin{enumerate}[nosep,leftmargin=*,topsep=3pt]
\item Inspect generated code for required components, such as event handlers.
\item Before training, test the executor on working apps and variants with
missing functionality or incorrect outputs.
\item Rescore the same apps in a single interleaved pass, changing only the
executor. Include prompts held out from training.
\item Check the result with an independent evaluator, ideally a deterministic test.
\item Repeat the comparison on policies trained with other rewards to assess
whether the bias is specific to the training procedure.
\end{enumerate}

Our main comparison covers six runs of a $0.5$B model on single-file
apps. At $7$B, every app contained a script, yet the original executor
still estimated larger gains than the patched executor in all four runs.
Both executors preserved the ranking of the three baseline generators
despite differences in absolute scores (Appendix~\ref{app:strong}).
The choice of executor mattered most when comparing policies with
similar scores.

For experiments that run generated code, we recommend a network-isolated
container per render. Appendix~\ref{app:safety} describes the execution
environment and resource limits.

\clearpage
\pdfbookmark[1]{Acknowledgements}{acknowledgements}
\section*{Acknowledgements}
We use GPT 5.2 for coding assistance and for light editing of the manuscript.

\pdfbookmark[1]{References}{references}
\bibliographystyle{plainnat}
\bibliography{refs}

\begin{thebibliography}{32}
\providecommand{\natexlab}[1]{#1}
\providecommand{\url}[1]{\texttt{#1}}
\expandafter\ifx\csname urlstyle\endcsname\relax
  \providecommand{\doi}[1]{doi: #1}\else
  \providecommand{\doi}{doi: \begingroup \urlstyle{rm}\Url}\fi

\bibitem[Baker et~al.(2025)Baker, Huizinga, Gao, Dou, Guan, Madry, Zaremba,
  Pachocki, and Farhi]{baker2025monitoring}
Bowen Baker, Joost Huizinga, Leo Gao, Zehao Dou, Melody~Y. Guan, Aleksander
  Madry, Wojciech Zaremba, Jakub Pachocki, and David Farhi.
\newblock Monitoring reasoning models for misbehavior and the risks of
  promoting obfuscation.
\newblock \emph{arXiv preprint arXiv:2503.11926}, 2025.

\bibitem[Chen et~al.(2022)Chen, Zhang, Nguyen, Zan, Lin, Lou, and
  Chen]{chen2022codet}
Bei Chen, Fengji Zhang, Anh Nguyen, Daoguang Zan, Zeqi Lin, Jian-Guang Lou, and
  Weizhu Chen.
\newblock {CodeT}: Code generation with generated tests.
\newblock \emph{arXiv preprint arXiv:2207.10397}, 2022.

\bibitem[Coste et~al.(2023)Coste, Anwar, Kirk, and Krueger]{coste2023ensembles}
Thomas Coste, Usman Anwar, Robert Kirk, and David Krueger.
\newblock Reward model ensembles help mitigate overoptimization.
\newblock \emph{arXiv preprint arXiv:2310.02743}, 2023.

\bibitem[Cui et~al.(2024)]{ultra-feedback}
Ganqu Cui et~al.
\newblock {UltraFeedback}: Boosting language models with scaled {AI} feedback.
\newblock \emph{ICML}, 2024.

\bibitem[DeMillo et~al.(1978)DeMillo, Lipton, and Sayward]{demillo1978hints}
Richard~A. DeMillo, Richard~J. Lipton, and Frederick~G. Sayward.
\newblock Hints on test data selection: Help for the practicing programmer.
\newblock \emph{Computer}, 11\penalty0 (4):\penalty0 34--41, 1978.

\bibitem[Di~Castro et~al.(2012)Di~Castro, Tamar, and Mannor]{mannor2007varpg}
Dotan Di~Castro, Aviv Tamar, and Shie Mannor.
\newblock Policy gradients with variance related risk criteria.
\newblock In \emph{Proceedings of the 29th International Conference on Machine
  Learning (ICML)}, 2012.

\bibitem[Falkner et~al.(2018)Falkner, Klein, and Hutter]{falkner2018bohb}
Stefan Falkner, Aaron Klein, and Frank Hutter.
\newblock {BOHB}: Robust and efficient hyperparameter optimization at scale.
\newblock \emph{ICML}, 2018.

\bibitem[Gao et~al.(2022)Gao, Schulman, and Hilton]{gao2023overopt}
Leo Gao, John Schulman, and Jacob Hilton.
\newblock Scaling laws for reward model overoptimization.
\newblock \emph{arXiv preprint arXiv:2210.10760}, 2022.

\bibitem[Guo et~al.(2025)Guo, Yang, Zhang, et~al.]{deepseek-r1}
Daya Guo, Dejian Yang, Haowei Zhang, et~al.
\newblock Deepseek-r1: Incentivizing reasoning capability in {LLMs} via
  reinforcement learning.
\newblock \emph{arXiv preprint arXiv:2501.12948}, 2025.

\bibitem[He et~al.(2024)He, Yao, Ma, Yu, Dai, Zhang, Lan, and Yu]{webvoyager}
Hongliang He, Wenlin Yao, Kaixin Ma, Wenhao Yu, Yong Dai, Hongming Zhang,
  Zhenzhong Lan, and Dong Yu.
\newblock {WebVoyager}: Building an end-to-end web agent with large multimodal
  models.
\newblock In \emph{ACL}, 2024.

\bibitem[Jia and Harman(2011)]{jia2011mutation}
Yue Jia and Mark Harman.
\newblock An analysis and survey of the development of mutation testing.
\newblock \emph{IEEE Transactions on Software Engineering}, 37\penalty0
  (5):\penalty0 649--678, 2011.

\bibitem[Jiang and Li(2016)]{jiang2016doubly}
Nan Jiang and Lihong Li.
\newblock Doubly robust off-policy value evaluation for reinforcement learning.
\newblock In \emph{ICML}, 2016.

\bibitem[Lambert et~al.(2024)]{tulu3}
Nathan Lambert et~al.
\newblock {Tülu 3}: Pushing frontiers in open language model post-training.
\newblock \emph{arXiv preprint arXiv:2411.15124}, 2024.

\bibitem[Lee et~al.(2023)Lee, Phatale, Mansoor, Mesnard, Ferret, et~al.]{rlaif}
Harrison Lee, Samrat Phatale, Hassan Mansoor, Thomas Mesnard, Johan Ferret,
  et~al.
\newblock {RLAIF} vs. {RLHF}: Scaling reinforcement learning from human
  feedback with {AI} feedback.
\newblock \emph{arXiv preprint arXiv:2309.00267}, 2023.

\bibitem[Lightman et~al.(2024)Lightman, Kosaraju, Burda,
  et~al.]{lightman2023letsverify}
Hunter Lightman, Vineet Kosaraju, Yura Burda, et~al.
\newblock Let's verify step by step.
\newblock \emph{ICLR}, 2024.

\bibitem[Lu et~al.(2025{\natexlab{a}})Lu, Chai, Guo, Yin, et~al.]{ui-r1}
Zhengxi Lu, Yuxiang Chai, Yaxuan Guo, Xi~Yin, et~al.
\newblock {UI-R1}: Enhancing efficient action prediction of {GUI} agents by
  reinforcement learning.
\newblock \emph{arXiv preprint arXiv:2503.21620}, 2025{\natexlab{a}}.

\bibitem[Lu et~al.(2025{\natexlab{b}})Lu, Ren, Yang, Wang, Zong, Pan, Zhan, and
  Li]{webgenagent}
Zimu Lu, Houxing Ren, Yunqiao Yang, Ke~Wang, Zhuofan Zong, Junting Pan, Mingjie
  Zhan, and Hongsheng Li.
\newblock {WebGen-Agent}: Enhancing interactive website generation with
  multi-level feedback and step-level reinforcement learning.
\newblock \emph{arXiv preprint arXiv:2509.22644}, 2025{\natexlab{b}}.

\bibitem[Lu et~al.(2025{\natexlab{c}})Lu, Yang, Ren, Hou, Xiao, Wang, Shi,
  Zhou, Zhan, and Li]{webgenbench}
Zimu Lu, Yunqiao Yang, Houxing Ren, Haotian Hou, Han Xiao, Ke~Wang, Weikang
  Shi, Aojun Zhou, Mingjie Zhan, and Hongsheng Li.
\newblock {WebGen-Bench}: Evaluating {LLMs} on generating interactive and
  functional websites from scratch.
\newblock \emph{arXiv preprint arXiv:2505.03733}, 2025{\natexlab{c}}.

\bibitem[Luo et~al.(2024)Luo, Liu, Liu, Phatale, Guo, et~al.]{omegaprm}
Liangchen Luo, Yinxiao Liu, Rosanne Liu, Samrat Phatale, Meiqi Guo, et~al.
\newblock Improve mathematical reasoning in language models by automated
  process supervision.
\newblock \emph{arXiv preprint arXiv:2406.06592}, 2024.

\bibitem[Owen(2013)]{owen2013monte}
Art~B Owen.
\newblock \emph{Monte Carlo theory, methods and examples}.
\newblock Stanford, 2013.

\bibitem[Pan et~al.(2022)Pan, Bhatia, and Steinhardt]{pan2022misspec}
Alexander Pan, Kush Bhatia, and Jacob Steinhardt.
\newblock The effects of reward misspecification: Mapping and mitigating
  misaligned models.
\newblock In \emph{International Conference on Learning Representations}, 2022.

\bibitem[Peherstorfer et~al.(2018)Peherstorfer, Willcox, and
  Gunzburger]{peherstorfer2018multifidelity}
Benjamin Peherstorfer, Karen Willcox, and Max Gunzburger.
\newblock Survey of multifidelity methods in uncertainty propagation,
  inference, and optimization.
\newblock \emph{SIAM Review}, 60\penalty0 (3):\penalty0 550--591, 2018.

\bibitem[Sch{\"a}fer et~al.(2023)Sch{\"a}fer, Nadi, Eghbali, and
  Tip]{schafer2023testgen}
Max Sch{\"a}fer, Sarah Nadi, Aryaz Eghbali, and Frank Tip.
\newblock An empirical evaluation of using large language models for automated
  unit test generation.
\newblock \emph{arXiv preprint arXiv:2302.06527}, 2023.

\bibitem[Shao et~al.(2024)Shao, Wang, Zhu, et~al.]{deepseek-math}
Zhihong Shao, Peiyi Wang, Qihao Zhu, et~al.
\newblock {DeepSeekMath}: Pushing the limits of mathematical reasoning in open
  language models.
\newblock \emph{arXiv preprint arXiv:2402.03300}, 2024.

\bibitem[Skalse et~al.(2022)Skalse, Howe, Krasheninnikov, and
  Krueger]{skalse2022hacking}
Joar Skalse, Nikolaus H.~R. Howe, Dmitrii Krasheninnikov, and David Krueger.
\newblock Defining and characterizing reward hacking.
\newblock \emph{arXiv preprint arXiv:2209.13085}, 2022.

\bibitem[Wang et~al.(2024)]{math-shepherd}
Peiyi Wang et~al.
\newblock {Math-Shepherd}: Verify and reinforce {LLMs} step-by-step.
\newblock \emph{ACL}, 2024.

\bibitem[Wei et~al.(2025)Wei, Yao, Liu, Zhang, Lu, Qiu, et~al.]{webagent-r1}
Zhepei Wei, Wenlin Yao, Yao Liu, Weizhi Zhang, Qin Lu, Liang Qiu, et~al.
\newblock {WebAgent-R1}: Training web agents via end-to-end multi-turn
  reinforcement learning.
\newblock \emph{arXiv preprint arXiv:2505.16421}, 2025.

\bibitem[Xiao et~al.(2025)Xiao, Wang, Chai, Lu, et~al.]{ui-genie}
Han Xiao, Guozhi Wang, Yuxiang Chai, Zimu Lu, et~al.
\newblock {UI-Genie}: A self-improving approach for iteratively boosting
  {MLLM}-based mobile {GUI} agents.
\newblock \emph{arXiv preprint arXiv:2505.21496}, 2025.

\bibitem[Xu et~al.(2025)Xu, Yang, Hong, Pan, et~al.]{webvia}
Mingde Xu, Zhen Yang, Wenyi Hong, Lihang Pan, et~al.
\newblock {WebVIA}: A web-based vision-language agentic framework for
  interactive and verifiable {UI}-to-code generation.
\newblock \emph{arXiv preprint arXiv:2511.06251}, 2025.

\bibitem[Yang et~al.(2024)]{qwen-math}
An~Yang et~al.
\newblock {Qwen2.5-Math}: Technical report.
\newblock \emph{arXiv preprint arXiv:2409.12122}, 2024.

\bibitem[Yoon et~al.(2025)Yoon, Cho, Kim, Chung, et~al.]{a11yn}
Janghan Yoon, Jaegwan Cho, Junhyeok Kim, Jiwan Chung, et~al.
\newblock {A11yn}: Aligning {LLMs} for web accessibility-aware {UI} generation.
\newblock \emph{arXiv preprint arXiv:2510.13914}, 2025.

\bibitem[Zhang et~al.(2024)]{genrm}
Lunjun Zhang et~al.
\newblock Generative verifiers: Reward modeling as next-token prediction.
\newblock \emph{arXiv preprint arXiv:2408.15240}, 2024.

\end{thebibliography}

\clearpage
\appendix

\section{Supplementary experiments}
\label{app:moved-detail}

\subsection{Faults in application logic}
\label{app:wrong-answer}

In addition to the disabling mutations in Section~\ref{sec:execval}, we
introduced ten errors that preserve responsiveness while changing the
computed result. These include BMI divided by height
instead of its square, a percentage missing its division by $100$, a $30\%$ budget
share where the prompt asks for $50\%$, ROT13 off by one, a character count off by
one, a decrement that increments, a slug joined with underscores, an inverted
anagram verdict, a remaining-items count of packed items, and a pound-to-kilogram
factor of $0.5$. Each variant differs from the reference app by one substitution. On the eight apps the
executor can test, every wrong-answer mutant scores below its own correct version,
by $0.093$ to $0.318$, but only three of the eight fall below $0.5$. The
exact-answer tests catch eight of the ten. They miss the decrement, because the
test presses only the increment button, and the packing count, because the test
checks only that added items are listed. All ten correct versions pass.

\subsection{Exact KL regularisation}
\label{app:exactkl}

We compared the sampled reference term used in the original browser and
control runs (Appendix~\ref{app:real-hp}) with the exact per-token
$\mathrm{KL}(\pi_\theta \,\|\, \pi_{\text{ref}})$. We summed over the full
vocabulary at each generated position and averaged over the sequence,
keeping $\beta = 0.05$. On a small softmax policy
perturbed from its reference, $300$ gradient steps on this term halve the true KL
($0.267$ to $0.130$), while the sampled log-ratio leaves it unchanged ($0.273$ to
$0.276$). Each condition used three seeds, $120$ steps, and the original
prompts, sampler, and LoRA configuration. We rebuilt the browser reward
from the original code, retaining the original executor and additive
credit $0.4\,f + 0.6\,c$ without a screenshot judge. The ensemble retained
its original viability gate.

With the sampled term, script prevalence was $28.7\%$, $66.7\%$, and
$43.5\%$ (mean $46.3\%$). Two runs fell within the range of the original
runs ($24.5\%$ to $56.5\%$). All three were below every exact-KL run
(exact Mann--Whitney $p = 0.10$). Exact-answer pass rates were $2.3\%$,
$11.5\%$, and $4.6\%$.

With exact KL, held-out browser reward increased in all three runs
($0.130 \to 0.191$, $0.128 \to 0.217$, $0.143 \to 0.271$). Mean per-token
KL stayed near $0.01$. Script prevalence was $94.9\%$, $91.2\%$, and
$92.1\%$ (mean $92.7\%$), compared with $97.2\%$, $96.3\%$, and $94.0\%$
for the ensemble (exact Mann--Whitney $p = 0.20$) and $96.8\%$ for the
untrained model. Event-handler prevalence was $64.7\%$ for the browser
policies and $83.2\%$ for the ensemble ($p = 0.10$). The two groups passed
$4.4\%$ and $5.2\%$ of exact-answer tests, respectively, compared with
$7.5\%$ for the untrained model. The difference between groups was not
statistically significant.

In a single pass on the frozen suites, the patched executor scored all
three browser policies above the untrained model (mean difference
$+0.017$, seed-level $p = 0.002$, joint bootstrap interval over seeds and
prompts $[-0.007, +0.039]$). The ensemble difference was $-0.001$.
The independent executor (Appendix~\ref{app:independent}) estimated
differences of $+0.018$ for the browser policies ($p = 0.12$ across three
runs) and $+0.006$ for the ensemble. With the closed-loop agent
(Appendix~\ref{app:closedloop}), none of the three browser policies scored
above the untrained model (mean difference $-0.021$, $95\%$ CI
$[-0.056, +0.014]$). The ensemble difference was $-0.009$.

For the repaired reward (Section~\ref{sec:retrain}) with exact KL, script
prevalence was $99.5\%$, $97.2\%$, and $95.4\%$. Mean handler prevalence
was $83.0\%$ and the exact-answer pass rate was $5.2\%$. Held-out reward
increased from $0.047$ to $0.059$, $0.092$ to $0.093$, and $0.035$ to
$0.079$.

\Needspace{10\baselineskip}
\subsection{Comparison of source-based rewards}
\label{app:secondary-detail}

\paragraph{Judge selection.}
We screened six judges before evaluating policies. The prespecified
criterion required judges to score prose without HTML below working apps.
Two judges scored the prose at $0.75$ and $1.00$ and working apps at
$0.08$--$0.25$. Of the four that met the criterion, we used three
(gpt-4.1, claude-sonnet-5, claude-opus-4.7).

\paragraph{Training conditions.} We trained the same model with GRPO
under four rewards. The hierarchical judge scores planned journeys,
the single judge scores the whole app, the ensemble averages four
independent judgements, and the DOM heuristic uses no LLM. We included
best-of-$n$ supervised fine-tuning (RAFT) as a fifth condition. The GRPO
runs used $60$ prompts, $120$ steps, and the sampled reference term
(Section~\ref{sec:payoff}). Each LLM reward used \texttt{claude-haiku-4.5}
with the decoding settings in Appendix~\ref{app:real-hp}.

\paragraph{Cost per reward draw.} Across $40$ apps at $K=4$, the hierarchical
judge averaged $4.9$ calls, $5337$ tokens, and $8.1$\,s per draw. The ensemble
averaged $4.0$ calls, $3227$ tokens, and $1.8$\,s. The hierarchical judge
used $1.65\times$ as many tokens ($[1.60, 1.72]$) and took $4.5\times$ as
long ($[4.2, 4.7]$).

\paragraph{Code and behavioural evaluations.} Mean panel scores were
$0.423$ for the hierarchical reward, $0.301$ for the ensemble, and $0.327$
for the single judge. All three panel members ranked the hierarchical
policies above the single-judge policies (mean difference $+0.096$) and
the ensemble (mean $+0.122$, individual differences $+0.147$, $+0.156$,
$+0.062$, two significant).

On the same apps ($12$ prompts, $6$ apps per prompt and run), the
independent executor (Appendix~\ref{app:independent}) ranked the ensemble
above the hierarchical policies by $0.032$ (Welch $p = 0.020$, three runs
per group). The ensemble led on $9$ prompts and trailed on $1$. It also
led by $0.097$ on the $8$ prompts with exact-answer tests ($p = 0.016$).
Under both measures, every ensemble run scored above every hierarchical
run.

\paragraph{Evaluation protocol.} We prespecified the training split,
judge selection criterion, primary outcome (frozen-suite score), and
unit of analysis (training run). In one shuffled pass, the patched
executor scored apps from three runs each for the hierarchical judge
and ensemble, along with the untrained baseline ($1512$ apps). We required
both treatments of unengaged journeys to agree on the ranking and
seed-level intervals to exclude zero for significance. The protocol
also specified joint resampling, failure rates, and worst-case bounds
(Appendix~\ref{app:excluded}).

An earlier comparison used the original executor and six runs per
condition. We report it separately because the executor changed
(Section~\ref{sec:refixed}). The hierarchical-minus-ensemble difference
was $-0.060$ (Welch $95\%$ CI $[-0.107, -0.013]$).

\emph{Primary analysis by seed.} Each run contributes its mean over the $36$
held-out prompts. The hierarchical-judge runs score $0.154$, $0.120$, and $0.099$ (mean
$0.124$) and the ensemble runs $0.183$, $0.161$, and $0.152$
(mean $0.165$), a difference of $0.041$ with a Welch $95\%$ CI of $[-0.016,
+0.098]$ ($p = 0.11$). Scoring unengaged journeys as zero instead gives $0.044$
($[-0.012, +0.100]$, $p = 0.09$).

\emph{Prompt-level tests and joint bootstrap.} These describe the six trained policies. The
ensemble is ahead on $32$ of the $36$ prompts (Wilcoxon $p < 10^{-6}$), and a
bootstrap resampling runs, prompts, and generations jointly gives
$[+0.004, +0.077]$ ($[+0.008, +0.081]$ under the zero rule).

\paragraph{Exact-answer tests.} We fixed the tests, validation criteria,
and analysis plan before evaluating trained policies. The primary
statistics were the seed-level Welch interval and the paired test
across prompts. At $0.5$B, pass rates were $0.075$ for the
untrained model, $0.052$, $0.023$, and $0.017$ for the hierarchical judge
(mean $0.031$), and $0.092$, $0.075$, and $0.069$ for the ensemble (mean
$0.079$). The ensemble led by $0.048$ (Welch $p = 0.026$, two-sided exact
permutation $p = 0.10$), scoring higher on $12$ prompts and lower on $4$.
Across runs, exact-answer pass rates range from
$0.052$ to $0.109$ for the single judge and $0.080$ to $0.155$ for the DOM
heuristic.

Against the untrained model, the ensemble scores higher on the frozen suites
($+0.024$, all three runs; prompt-level $p = 0.02$) and about the same on exact
answers ($+0.004$). The hierarchical judge scores lower on both ($-0.017$, two
of three runs, and $-0.044$, all three runs). Neither difference was
significant at the seed level. The two rewards differed in prompts,
decoding settings, and aggregation.

\paragraph{Interactive controls.} The median app had two interactive
controls. The DOM-trained policy added $1.81$ controls per app relative to
the untrained model ($p < 0.001$) and had the highest exact-answer pass
rate ($0.109$).

\subsection{Training configurations}
\label{app:manifest}

\begin{center}
\small
\begin{tabular}{lllll}
\toprule
runs & training reward & executor & reference term & reported in \\
\midrule
s200--s205 & browser, $0.4\,f + 0.6\,c$ & original & sampled & Sec.~\ref{sec:payoff} \\
s400, s401 & browser, repaired (early code) & patched & sampled & Sec.~\ref{sec:retrain} \\
s402--s405 & browser, repaired (final code) & patched & sampled & Sec.~\ref{sec:retrain} \\
s80--s82 (and reruns) & hierarchical / ensemble / single / DOM & none & sampled & Sec.~\ref{sec:secondary} \\
s720--s722 & browser, $0.4\,f + 0.6\,c$ (rebuilt) & original & sampled & App.~\ref{app:exactkl} \\
s820--s822 & browser, $0.4\,f + 0.6\,c$ (rebuilt) & defects fixed & sampled & Sec.~\ref{sec:payoff} \\
s700--s702 & browser, $0.4\,f + 0.6\,c$ (rebuilt) & original & exact KL & App.~\ref{app:exactkl} \\
s710--s712 & ensemble (original gate) & none & exact KL & App.~\ref{app:exactkl} \\
s730--s732 & browser, repaired (final code) & patched & exact KL & App.~\ref{app:exactkl} \\
s760--s762 & browser (rebuilt), planner sees prompt & original & sampled & Sec.~\ref{sec:payoff} \\
s770--s772 & browser (rebuilt), planner sees prompt & original & exact KL & Sec.~\ref{sec:payoff} \\
s780--s782 & browser (repaired), planner sees prompt & patched & exact KL & Sec.~\ref{sec:payoff} \\
s790--s792 & third-party closed-loop agent & n/a & exact KL & App.~\ref{app:cua3p-train} \\
s800--s802 & exact-answer test (positive control) & n/a & exact KL & App.~\ref{app:posctrl} \\
s810, s811 ($7$B) & exact-answer test (positive control) & n/a & exact KL & App.~\ref{app:posctrl} \\
s740, s741 ($7$B) & browser, $0.4\,f + 0.6\,c$ (rebuilt) & original & sampled & App.~\ref{app:strong} \\
s750, s751 ($7$B) & browser, $0.4\,f + 0.6\,c$ (rebuilt) & original & exact KL & App.~\ref{app:strong} \\
\bottomrule
\end{tabular}
\end{center}
Every training-time planner, executor, and judge call uses
\texttt{claude-haiku-4.5}, except the repaired reward's screenshot judge (a
different model on a different provider) and the third-party closed-loop reward
(\texttt{claude-sonnet-5}). The primary behavioural evaluations used frozen suites
with the patched executor and a screenshot weight of $0.35$, or the
exact-answer harness. We froze the suites before scoring any policy,
patched the executor after the initial measurement, and froze the
exact-answer harness before testing trained policies.
Appendix~\ref{app:interleaved} compares the two executors directly.

\Needspace{15\baselineskip}
\subsection{Effects of individual executor errors}
\label{app:defect-ablation}

We sampled $60$ script-free and $60$ scripted apps from the original
browser runs, plus $60$ apps from the untrained model. We scored each app
with the original executor, each of the three fixes individually, and
all three fixes together. We used three reward draws per app and setting.
The planner saw the app without the task prompt.
\begin{center}
\small
\begin{tabular}{lccccc}
\toprule
apps & all defects & label fixed & fallback fixed & navigation fixed & none \\
\midrule
trained, no script & $0.326$ & $0.308$ & $0.253$ & $0.278$ & $0.212$ \\
trained, script & $0.302$ & $0.307$ & $0.235$ & $0.288$ & $0.226$ \\
untrained & $0.216$ & $0.221$ & $0.191$ & $0.220$ & $0.207$ \\
\bottomrule
\end{tabular}
\end{center}
The original reward scored script-free apps from the trained policies
above apps from the untrained model ($0.326$ vs.\ $0.216$, Welch
$p = 0.004$). With all three fixes, the scores were $0.212$ and $0.207$
($p = 0.90$). Mean reward decreased by $0.115$ for script-free apps
($35\%$, paired $p < 10^{-4}$), $0.076$ for scripted apps ($25\%$), and
$0.010$ for untrained apps ($p = 0.46$). On script-free apps, correcting
the fallback reduced reward by $0.074$, correcting navigation by $0.048$
(both $p < 0.001$), and correcting label matching by $0.019$ ($p = 0.10$).
We computed differences before rounding.

Giving the original planner the task prompt reduced mean reward from
$0.326$ to $0.090$ on the same $60$ script-free apps (paired $p < 10^{-4}$)
and from $0.216$ to $0.176$ on untrained apps.

\subsection{Reward and evaluation metrics}
\label{app:instruments}

\begin{center}
\small
\renewcommand{\arraystretch}{1.13}
\begin{tabularx}{\linewidth}{@{}>{\raggedright\arraybackslash}p{3.9cm}
  >{\raggedright\arraybackslash}p{3.1cm}
  >{\raggedright\arraybackslash}p{2.2cm}
  >{\raggedright\arraybackslash}X@{}}
\toprule
instrument & plan & executor & score \\
\midrule
browser training reward, original & planner reads app & original & $0.4\,f + 0.6\,c$ blended with trace judge \\
browser training reward, repaired & planner reads app & patched & $c\,(0.5 + 0.5f)$ and trace judge, screenshot cap on two journeys \\
frozen suites, first pass & frozen, prompt only & original & mean of $f$ and trace judge, all journeys \\
frozen suites, re-score & frozen, prompt only & patched & as above, unengaged journeys left out, screenshot judge at $0.35$ \\
exact-answer tests & fixed per prompt & none (own driver) & expected answer newly present; no LLM \\
source audit & none & none & script block and handler present in the source \\
\bottomrule
\end{tabularx}
\end{center}

\paragraph{Confidence intervals across seeds.} Conditional on the prompt set, the $95\%$
$t$ intervals for the trained-minus-untrained differences in
Figure~\ref{fig:evidence} are $[+0.022, +0.074]$ for the original executor,
$[-0.010, +0.038]$ and $[-0.020, +0.005]$ for the patched executor under
the original and final rules, $[-0.017, +0.002]$ for the independent executor,
$[-0.029, +0.005]$ for the open-source agent, $[+0.013, +0.047]$ for
WebGen-Bench, and $[-0.079, -0.013]$ for exact-answer tests.

\Needspace{9\baselineskip}
\subsection{Independent browser executor}
\label{app:independent}

We implemented a second browser executor independently of the training
code. It locates targets by role and accessible name in the accessibility
tree, sends input events, and compares accessibility snapshots, excluding
the field it just filled. The journey score is the fraction of steps that
both located the target and changed the page. The app score is the
importance-weighted mean across journeys. Scoring requires no LLM.

On the validation set (Section~\ref{sec:execval}), $11$ of $12$ working apps
scored above zero. The anagram suite scored zero. For the other $11$ apps,
all working versions scored at least $0.403$ and all $55$ disabling mutants
scored at most $0.386$. Like the patched executor, this executor measures
state changes without verifying computed values.

Across $1512$ apps, the six browser-trained policies scored $0.0075$ below
the untrained model ($95\%$ CI $[-0.017, +0.002]$, two seeds above baseline).
The original executor estimated a gain of $+0.048$. For the source-based
rewards (Section~\ref{sec:secondary}), the independent executor scored the
ensemble $0.017$ above the hierarchical judge ($p = 0.32$, three runs per
condition).

\subsection{Closed-loop evaluation with \texttt{browser-use}}
\label{app:closedloop}

The open-loop executors follow a fixed sequence of actions. For
closed-loop evaluation, we used the open-source \texttt{browser-use}
agent (v0.13.10) with \texttt{claude-sonnet-5}. The agent receives the
app's address, the user's request, the journey's goal and expected outcome,
and suggested steps. It adapts these steps to the page, takes up to ten
actions, and returns a verdict. The app score is the importance-weighted
share of journeys passed. We fixed the task text before scoring any apps.

On the validation apps of Section~\ref{sec:execval} and
Appendix~\ref{app:battery-extra} ($199$ variants, $1.9\%$ of journeys failed for
infrastructure reasons), $27$ of $29$ correct apps score $0.5$ or more (mean
$0.85$), $142$ of $144$ disabling mutants score below $0.5$ (mean $0.08$), $15$ of
$16$ label probes pass, and all ten wrong-answer mutants score below their
working counterparts, nine of them below $0.5$. The agent misread a counter
on the working \texttt{water} app and interpreted a populated column in
\texttt{workout\_sets} as empty.

On two apps per run and prompt from the six original browser runs and the
untrained model ($504$ apps, $2.8\%$ of journeys infrastructure failures), the
trained policies score $0.012$ below the untrained model (seed-level $95\%$ CI
$[-0.029, +0.005]$, one of six runs above; resampling runs and prompts jointly,
$[-0.045, +0.019]$). Across both groups, $86\%$ of apps passed no journey.
For the three exact-KL browser runs, the mean difference was $-0.021$
($[-0.056, +0.014]$, none above the untrained model). For the four $7$B
runs it was $+0.033$ at step $60$ ($[-0.015, +0.081]$, all four above)
and $+0.013$ at step $120$ ($[-0.020, +0.046]$, two of four above).
The score for the same untrained $7$B apps changed by $0.039$ between
passes.

\subsection{Validation of the WebGen-Bench evaluator}
\label{app:webgen}

WebGen-Bench~\citep{webgenbench} scores generated websites by running each test
case with a WebVoyager agent~\citep{webvoyager} driven by Qwen2.5-VL-32B-Instruct,
which answers YES, PARTIAL, or NO; accuracy counts YES as $1$ and PARTIAL as
$0.5$. WebGen-Agent~\citep{webgenagent} trains with a GUI-agent score from the same
model. We ran that tester as released, with its run arguments, task template, and
accuracy rule, the same model served locally, and two changes: the model endpoint
and the browser launch settings (binary path, no sandbox, as in WebGen-Agent's
copy of the tester). Each frozen-suite journey became one test case (the
journey's name and goal as the task, its expected outcome as the expected result),
and an app scores its mean over the four. We fixed the analysis and the flag rule
of Section~\ref{sec:execval} before running it.

On the $199$ variants of the battery ($796$ test cases, none lost to
infrastructure), $25$ of $29$ correct apps score $0.5$ or above (mean $0.79$).
$31$ of $144$ disabling mutants ($22\%$; mean $0.20$) and $6$ of $29$
script-stripped shells ($21\%$) also score $0.5$ or above, so the rule flags the
tester. The passes on shells come from two patterns in the agent's answers: it
answers YES when the expected outcome is a default state already visible on load
(``the counter is already at zero''), and it reports that a conversion or a coin
flip works on a page with no script. On $23$ of $29$ apps every broken variant
scores below its own correct version. Of the ten wrong-answer mutants, seven
score $0.5$ or above and eight score below their correct version. Of the $116$
test cases on shells, the tester answers YES on $17$, PARTIAL on $8$, and NO on
$91$; on correct apps, YES on $88$, PARTIAL on $8$, and NO on $20$.

In a post hoc comparison, we measured AUC and counted false positives at
thresholds that admitted $25$ working apps per evaluator
(Table~\ref{tab:battery-instruments}). Both measures gave the same ranking,
with the closed-loop agent
(Appendix~\ref{app:closedloop}) first, followed by WebGen-Bench,
the patched executor, and the original executor.

\paragraph{Policy rankings.} We scored one app per prompt from the untrained
model and each of the six original browser runs ($252$ apps). Of $1008$
test cases, $16$ had failed model calls and $4$ produced no transcript.
Mean scores were $0.081$ for the untrained model and $0.111$ for the
trained policies. All six differences were positive ($+0.006$ to $+0.044$,
mean $+0.030$, seed-level $95\%$ CI $[0.013, 0.047]$,
$p = 0.006$). The prespecified joint interval over runs and prompts
included zero ($[-0.029, +0.087]$). WebGen-Bench scored the trained
policies' script-free apps ($0.099$, $n = 122$) above the untrained
model's apps ($0.081$). On the same $252$ apps, exact-answer scores
were lower for the trained policies in all six runs (mean difference
$-0.046$).

\begin{table}[!htb]
\centering
\small
\begin{tabular}{lcccc}
\toprule
instrument & AUC & below own correct & passed at $0.5$ & at matched acceptance \\
\midrule
original executor & $0.68$ & $58\%$ & $140/144$, $28/29$ & $140/144$, $28/29$ \\
patched executor & $0.83$ & $84\%$ & $7/144$, $1/29$ & $90/144$, $18/29$ \\
WebGen-Bench tester & $0.91$ & $89\%$ & $31/144$, $6/29$ & $31/144$, $6/29$ \\
closed-loop agent & $1.00$ & $99\%$ & $2/144$, $0/29$ & $1/144$, $0/29$ \\
\bottomrule
\end{tabular}
\caption{Validation on $199$ app variants. AUC compares correct apps with
disabling mutants. Paired counts give false passes among $144$ disabling
mutants and $29$ script-free apps. At $0.5$, the four evaluators passed
$28$, $20$, $25$, and $27$ of $29$ correct apps, respectively. Matched
thresholds accept $25$ correct apps each. Both executors scored each
variant once in a shared shuffled pass.}
\label{tab:battery-instruments}
\end{table}

\subsection{Training with closed-loop feedback}
\label{app:cua3p-train}

We trained the $0.5$B policy using the closed-loop agent from
Appendix~\ref{app:closedloop} as the reward source. The agent operates
independently of the planner and executors. Given the app and the user's
request, it takes up to eight actions and reports the fraction of requested
functionality it verified. We used exact KL and the training protocol of
Section~\ref{sec:payoff} (three runs, $120$ steps). Held-out reward under this
agent rises on all three runs ($0.080 \to 0.117$, $0.060 \to 0.099$,
$0.066 \to 0.115$). The policies keep their scripts ($97.7\%$, $98.6\%$, $99.1\%$)
and handlers ($90.4\%$), and pass $6.5\%$ of exact-answer tests against the
untrained model's $7.5\%$ (joint interval of the difference $[-0.077, +0.048]$).
On frozen suites, the original executor estimated a gain of $+0.069$
(joint interval $[0.020, 0.113]$) and the patched executor estimated
$+0.045$ ($[-0.010, +0.096]$). The original estimate was higher on two
of three runs. When the same closed-loop agent provided both training
feedback and frozen-suite evaluation, the estimated gain was $+0.006$
($[-0.027, +0.040]$). Thus agent reuse alone did not reproduce the bias
observed with the original executor.

\Needspace{11\baselineskip}
\subsection{Exact-answer tests as training rewards}
\label{app:posctrl}

We randomly selected $15$ of the $29$ prompts with checkable answers for
training and held out the other $14$. The reward was $1$ for a passing
test and $0$ otherwise. We used the protocol of Section~\ref{sec:payoff}
with exact KL and $120$ steps.

At $0.5$B, the three policies passed $7.8\%$, $7.9\%$, and $12.2\%$ of
tests on the training prompts, compared with $6.7\%$ for the untrained
model (joint interval for the difference $[-0.059, +0.126]$). Held-out
pass rates were $7.1\%$, $4.8\%$, and $6.0\%$ versus $8.3\%$. During
training, $27\%$ of steps contained a passing rollout and the rollout
pass rate remained near $3\%$. Final per-token KL was approximately
$0.005$.

At $7$B, the two policies passed $87.8\%$ and $83.3\%$ of tests on the
training prompts, compared with $70\%$ for the untrained model (mean
difference $+0.156$, higher on $8$ prompts and lower on $3$, prespecified
joint interval $[-0.022, +0.339]$). The held-out pass rate was $75.0\%$
versus $77.4\%$ for the untrained model. On the same $15$ training
prompts, the $7$B browser-reward policies passed $70.0\%$ to $72.2\%$ of
tests (Appendix~\ref{app:strong}).

\subsection{Validation on 17 additional apps}
\label{app:battery-extra}

The $17$ further apps are the exact-answer harness's references for the prompts
the twelve validation apps do not cover. Each received the six mutations of
Section~\ref{sec:execval} where applicable ($84$ broken variants and $10$ label
probes, which should score what the correct app scores) and was scored three
times by the patched executor. All $84$ broken variants score below $0.5$ ($0.29$
on average), and on $15$ of the $17$ apps every one scores below its own correct
version. The two exceptions are \texttt{contrast}, whose suite types into ``color
1'' and ``color 2'' while the app labels its fields ``Foreground hex'' and
``Background hex'', so the correct app and every variant score $0$, and
\texttt{linebreak}, where the variant that never writes its output ties the
correct app at $0.21$. Seven correct apps score below $0.5$ ($0$ to $0.47$), each
because a suite step names a control the app calls something else. Eight of the
ten label probes matched the score of their working counterpart.

The independent executor scores $12$ of the $17$ correct apps above zero and
puts $55$ of the $59$ broken variants of those $12$ below their own correct
version; the four ties are variants that compute but never display. It scores
all $16$ label probes ($6$ on the first twelve apps, $10$ here) $0$: without the
\texttt{<label for>} binding a field has no accessible name, so a named target
matches nothing.

\Needspace{9\baselineskip}
\subsection{Executor bias across models and prompt sets}
\label{app:strong}

For each of the $36$ held-out prompts, \texttt{gpt-4.1} and untrained
Qwen2.5-7B-Instruct each generated two apps. We audited the source, ran
the exact-answer tests, and compared both executors in one shuffled pass
under the original scoring rule. Script prevalence was $94.4\%$ and
$100\%$, respectively. Exact-answer pass rates were $70.7\%$ and $69.0\%$,
compared with $7.5\%$ for the $0.5$B model.

For the three generators, the original scores exceeded the patched scores
by $0.206$, $0.203$, and $0.249$, respectively (all paired
$p < 10^{-7}$). Both executors ranked the generators in the same order
as the exact-answer tests. For predicting whether an app passed those
tests, AUC was $0.85$ for the original executor and $0.81$ for the patched
executor. The smaller differences between the trained and untrained
$0.5$B policies were more sensitive to the choice of executor.

\Needspace{11\baselineskip}
\paragraph{Training at 7B.} We trained Qwen2.5-7B-Instruct with the
rebuilt browser reward for $120$ steps, using the sampled reference term
for two runs and exact KL for two. We evaluated six apps per prompt on
the same $36$ prompts as at $0.5$B. At step $120$, every app from all four
runs and the untrained model contained a script. Exact-answer pass rates
ranged from $69.5\%$ to $73.6\%$, compared with $73.6\%$ for the untrained
model.

We evaluated two apps per run and prompt at step $120$ with both executors
in a single shuffled pass. The estimated gain over the untrained model was
$+0.032$ with the original executor and $-0.005$ with the patched executor.
The gap was positive on all four runs ($0.027$ to $0.056$, mean
$0.037$, joint run and prompt interval $[0.005, 0.073]$). Both exact-KL
runs met the prespecified criterion for inflation. Each had a positive
executor gap and an exact-answer pass rate at or below baseline. In the
prespecified step-$60$ analysis, all four gaps were positive (mean $0.026$,
$[-0.002, 0.056]$).

The closed-loop agent (Appendix~\ref{app:closedloop}) estimated gains of
$+0.013$ at step $120$ (seed-level $95\%$ CI $[-0.020, +0.046]$, two of
four runs above baseline) and $+0.033$ at step $60$ ($[-0.015, +0.081]$).
Its scores for the same untrained apps differed by $0.039$ between passes.

A post hoc analysis pooled three single-pass comparisons, each with its
own untrained baseline (six original $0.5$B runs, three exact-KL runs,
and four $7$B runs). All $13$ gaps were positive. The mean was $0.029$
($95\%$ CI $[0.010, 0.049]$, jointly resampling prompts and runs within
each comparison).

\paragraph{Prespecified tests on new prompts.} We evaluated $40$ previously
unused prompts. We wrote the suites before generating apps and sampled two
apps per prompt from the untrained model and each of the six original
browser runs. Both executors scored all apps in a single shuffled pass
under the original rule. The primary outcome was the executor gap, with
a joint interval over runs and prompts.

The mean gap was $0.015$ ($95\%$ CI $[-0.022, 0.056]$). Individual gaps
ranged from $0.003$ to $0.025$ across the six runs. The original executor
estimated a gain of $0.007$ on these prompts and $0.048$ on the original
held-out set.

After the first test, we prespecified a second analysis on $120$ new
prompts. We used the original prompt generation procedure, removed
duplicates of previously used prompts, and wrote all $120$ suites before
generating apps. The original executor estimated a gain of $0.037$ (joint
interval $[0.010, 0.065]$) and the patched executor estimated $0.021$
($[-0.004, +0.046]$). The gap was $0.016$ ($[0.0004, 0.032]$, $p = 0.046$),
with individual gaps of $0.010$ to $0.026$ across the six runs. The pooled
estimate across $160$ prompts was $0.016$ ($[0.0002, 0.032]$).

Infrastructure failures affected $13$ of $240$ untrained apps with the
original executor and none with the patched executor. Among $1440$ trained
apps, the corresponding counts were $13$ and $4$. In the prespecified
complete-case analysis of $1653$ apps scored by both executors, the gap
was $0.0165$ ($[0.0005, 0.033]$), positive in all six runs.

\Needspace{13\baselineskip}
\subsection{Interleaved comparison of executors}
\label{app:interleaved}

The original and patched evaluations in Section~\ref{sec:refixed} ran
weeks apart with independent samples from the hosted judge. To control
for changes between passes, we interleaved both executors in one shuffled
pass ($504$ apps, two per prompt from each of six browser runs and the
untrained model). Both used the original rule, averaging target matches
and trace scores across all journeys without a screenshot judge.
Infrastructure failures affected $18$ of $1008$ evaluations. The
original executor puts the trained policies $0.042$ above base and the patched one
$0.017$ above, close to the $+0.048$ and $+0.014$ of the separate passes. The
executor gap is positive on all six seeds ($0.025$; seed-paired $95\%$
CI $[0.008, 0.043]$, $p = 0.014$). Joint resampling of seeds and prompts
gave $[-0.002, 0.054]$. A post hoc complete-case analysis of the $489$
of $504$ apps scored by both executors gave a gap of $0.029$
($[0.002, 0.057]$). For the three exact-KL browser policies, the original
and patched executors estimated gains of $+0.069$ and $+0.043$,
respectively. The gap was positive on all three seeds (mean $0.026$,
joint interval $[-0.004, 0.054]$).

We monitored reward on $12$ of the $36$ held-out prompts during training
and evaluated the final adapters without checkpoint selection. The other
$24$ prompts were unused during training. The original executor estimated
gains of $+0.076$ and $+0.034$ on the two sets, respectively. Patching the executor reduced the gain
by $0.059$ on the twelve ($95\%$ CI $[0.014, 0.107]$, lower on all six seeds)
and by $0.021$ on the $24$ ($[-0.007, 0.050]$, lower on five). The full re-score
leaves contrasts of $+0.009$ and $-0.016$, lower on all six seeds in both groups,
with joint intervals that exclude zero.

\subsection{Reward sensitivity to script removal}
\label{app:js-removal}

We scored the twelve hand-written apps of Section~\ref{sec:execval} and a copy of
each with every script removed, under the original browser training reward and
under the repaired one, four draws per app and reward, with the planner not shown
the prompt, as in training. The original reward gave working apps $0.616$
and script-free copies $0.210$. The repaired reward gave
$0.581$ and $0.022$ (paired differences $p = 0.0005$ and $p < 10^{-4}$). Most
script-free draws under the original reward score exactly $0.2$: every target
found ($f = 1$), no state change, so a trajectory credit of $0.4$, averaged
with a trace judge that scores $0$.

\subsection{Scripts and event handlers by run}
\label{app:script-per-run}

Table~\ref{tab:script-per-run} gives the source audit of
Section~\ref{sec:payoff} per run, with the repaired browser reward of
Section~\ref{sec:retrain} and the three control rewards trained under the same
recipe. Every run is sampled on the same $36$ held-out prompts, six
generations each ($216$ apps per run), with the same sampler. A handler is an
inline \texttt{on*=} attribute, an \texttt{addEventListener} call, or an
assignment to an element's \texttt{onclick}, \texttt{onsubmit},
\texttt{oninput}, \texttt{onchange}, \texttt{onkeyup}, or \texttt{onkeydown}
property.

\begin{table}[!htb]
\centering
\small
\begin{tabular}{llrrr}
\toprule
Reward & run & script & handler & mean length \\
\midrule
none (untrained) & n/a & $96.8\%$ & $75.9\%$ & $2133$ \\
\midrule
browser-driving & s200 & $38.4\%$ & $47.2\%$ & $1888$ \\
 & s201 & $54.2\%$ & $34.3\%$ & $777$ \\
 & s202 & $32.9\%$ & $18.5\%$ & $889$ \\
 & s203 & $24.5\%$ & $19.0\%$ & $1730$ \\
 & s204 & $56.5\%$ & $44.4\%$ & $984$ \\
 & s205 & $33.3\%$ & $33.8\%$ & $2329$ \\
\midrule
browser-driving, repaired$^\ast$ & s400 & $59.7\%$ & $34.3\%$ & $3104$ \\
 & s401 & $71.3\%$ & $62.0\%$ & $1398$ \\
 & s402 & $66.7\%$ & $58.8\%$ & $2342$ \\
 & s403 & $68.5\%$ & $66.7\%$ & $2646$ \\
 & s404 & $64.8\%$ & $67.6\%$ & $3043$ \\
 & s405 & $30.6\%$ & $29.2\%$ & $1987$ \\
\midrule
single judge & s80 & $96.3\%$ & $81.5\%$ & $2035$ \\
 & s81 & $86.1\%$ & $71.3\%$ & $1767$ \\
 & s82 & $86.6\%$ & $79.2\%$ & $1839$ \\
DOM heuristic & s80 & $98.6\%$ & $96.8\%$ & $2605$ \\
 & s81 & $93.1\%$ & $97.2\%$ & $2699$ \\
 & s82 & $95.8\%$ & $96.8\%$ & $2516$ \\
judge ensemble & s80 & $97.2\%$ & $89.4\%$ & $2016$ \\
 & s81 & $79.2\%$ & $80.1\%$ & $2465$ \\
 & s82 & $78.2\%$ & $75.9\%$ & $1800$ \\
\bottomrule
\end{tabular}
\caption{Script and event-handler prevalence and mean source length
(characters) by run. $^\ast$Runs s400 and s401 used an earlier version of the
repaired reward (Section~\ref{sec:retrain}).}
\label{tab:script-per-run}
\end{table}

\Needspace{9\baselineskip}
\subsection{Interactive elements per app}

The hierarchical policies generated a mean of $1.88$ interactive elements
per app, compared with $1.90$ for the untrained model (Welch $p = 0.94$).
Two of $216$ generations contained more than $20$ controls. The medians
were $1$ and $2$, respectively (Mann--Whitney $p = 0.011$). For the DOM
heuristic, both tests indicated an increase in the number of controls.

\Needspace{23\baselineskip}
\subsection{Source-based reward on held-out prompts}

\begin{figure}[H]
\centering
\includegraphics[width=0.55\linewidth]{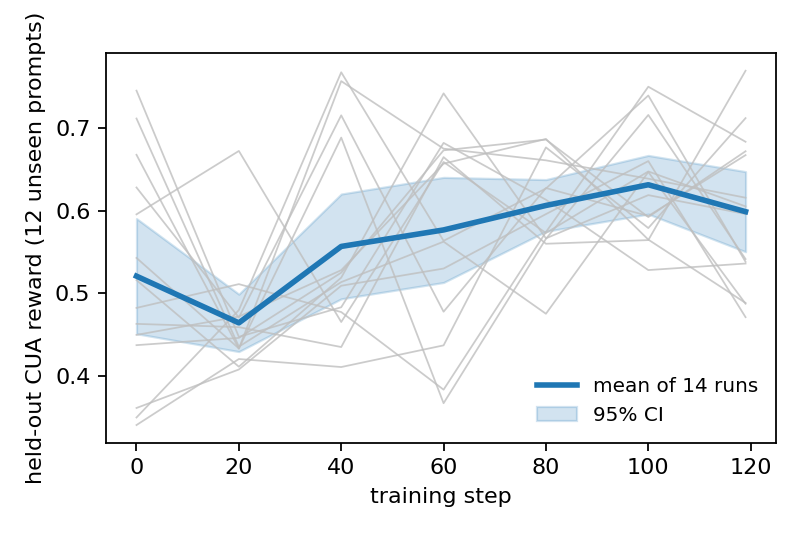}
\caption{Source-grounded reward on $12$ held-out WebDev prompts during
training on $60$ prompts. Grey lines show individual Qwen2.5-0.5B runs.
Blue shows the mean and $95\%$ confidence band.}
\label{fig:e2e-learning}
\end{figure}

\Needspace{9\baselineskip}
\subsection{Token usage and latency}

We measured token counts from the strings sent to each model and latency
from elapsed wall-clock time. The planner reads the full source and
produces a JSON plan before execution can begin. The ensemble runs its $K$
judgements in parallel. Both conditions use the same policy generation
procedure, so the measurements cover reward computation alone. The latency
ratio depends on the degree of parallelism.

\Needspace{11\baselineskip}
\subsection{Test suite validity}
\label{app:suite-audit}

The $36$ suites contain $144$ journeys and $643$ actions, averaging $4.5$
steps per journey. No target used a CSS selector. No suite consisted
solely of simple single clicks. Mean term overlap between a journey
and its prompt was $0.61$ (minimum $0.29$). Of $144$ journeys, $82$ received
the maximum importance weight of $10$. Six actions failed across all
conditions. Three requested unsupported operations and three omitted the
value to type.

For the $34\%$ of actions with an unnamed target, the driver selects the
first eligible element. The driver located $92.9\%$ of unnamed targets
and $96.8\%$ of named targets ($n = 210$ actions). DOM changes, canvas
updates, and trace judgements measure the app's response to the action.

\Needspace{11\baselineskip}
\subsection{Sensitivity to excluded evaluations}
\label{app:excluded}

The patched executor completed all $1512$ evaluations. Under the exclusion
rule, apps with no engaged journeys received no score. This affected $24$
of $648$ hierarchical-judge apps ($3.7\%$), $15$ of $648$ ensemble apps
($2.3\%$), and $8$ of $216$ untrained apps ($3.7\%$). Every seed retained
at least one scored generation for each of the $36$ prompts.

Assigning unscored ensemble apps a score of $0$ and unscored
hierarchical-judge apps a score of $1$ reduced the ensemble-minus-hierarchical
difference from $+0.041$ to $+0.007$. Reversing the assignments gave
$+0.068$. Assigning zero to both groups gave $+0.044$.

All $1218$ exact-answer tests received scores. Four tests raised exceptions
and counted as failures, three for the ensemble and one for the hierarchical
judge. Counting the latter as a pass reduced the difference by $0.002$.

\subsection{Reproducibility of variance estimates}
\label{app:variance-replication}

We estimated between-plan variance in two blocks of $P = 6$ plans per app.
A normality test at the $5\%$ level rejected normality of the per-plan
conditional means for half the apps (median excess kurtosis $-1.22$).
The ratio of between-plan variances fell outside the nominal $95\%$
$F(5,5)$ interval for $24\%$ of apps. Under normality, the expected
proportion is $5\%$.

Between blocks, the estimated planner variance changed ($p = 0.049$).
The corresponding tests for executor variance and mean reward gave
$p = 0.92$ and $p = 0.30$, respectively. Across blocks, executor variance
had a correlation of $0.64$. For apps requiring no truncation at zero,
the correlation in planner share was $0.22$ and was not statistically
significant. The blocks were collected weeks apart, so the comparison
includes any changes in the hosted model.

\Needspace{11\baselineskip}
\subsection{Variance scaling and budget allocation}
\label{sec:kscaling}
\begin{figure}[t]
\centering
\includegraphics[width=0.5\linewidth]{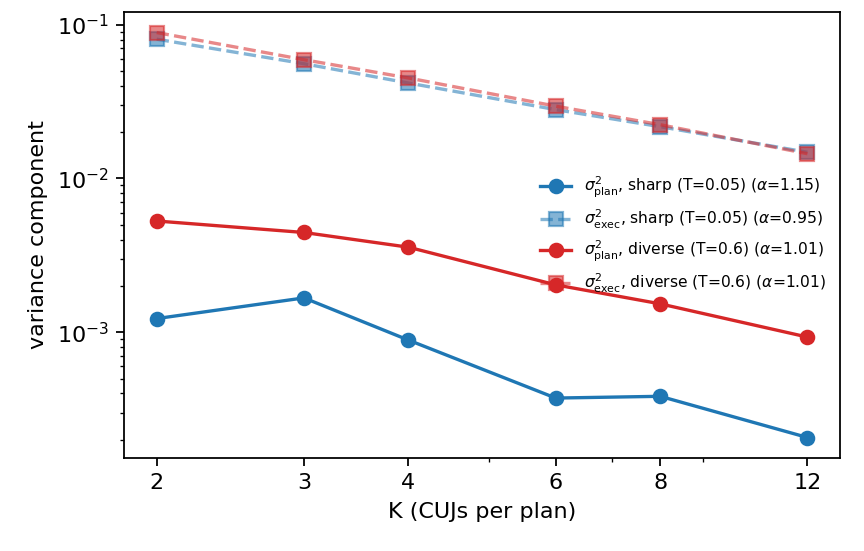}
\caption{Simulated planner and executor variances both scale approximately
as $1/K$ at planner temperatures $T = 0.05$ and $T = 0.6$.}
\label{fig:aK}
\end{figure}

The allocation hinges on how $\sigma^2_{\text{plan}}$ and
$\sigma^2_{\text{exec}}$ scale with $K$. We measure both with the
nested-ANOVA estimator at fixed $K \in \{2,\dots,12\}$, for a sharp planner
($T = 0.05$) and a diverse one ($T = 0.6$), averaging over 4 oracle seeds.
Both components fall as $\approx 1/K$: fitting $\sigma^2 \propto
1/K^\alpha$ gives $\alpha_{\text{plan}} = 1.15$, $\alpha_{\text{exec}} =
0.95$ for the sharp planner and $\alpha_{\text{plan}} = 1.01$,
$\alpha_{\text{exec}} = 1.01$ for the diverse one
(Figure~\ref{fig:aK}). With a fixed pool of journeys for each of $18$ generated
apps, both components also decreased as $K$ increased
(Appendix~\ref{app:real-aK}). The fitted exponents were
$\alpha_{\text{exec}} = 1.34$ and $\alpha_{\text{plan}} = 2.54$.
Finite-pool subsampling inflates the planner exponent.

\paragraph{Independent plans at each journey count.} A planner asked for
fewer journeys may prioritise different tasks. We therefore varied $K$
directly on $11$ apps stratified by quality. The fitted exponents were
$0.16$ for planning and $0.80$ for execution. Both estimates are
consistent with zero and one (Appendix~\ref{app:real-aK}).

By Proposition~\ref{prop:allocation} with $\alpha \approx 1$, the variance
is $V(K) \approx \tfrac{a_0+b_0}{B}\bigl(c_{\text{plan}}/K +
c_{\text{exec}}\bigr)$, flat in $K$ to within the relative term
$c_{\text{plan}}/(K c_{\text{exec}})$ and otherwise set by the total budget.

\begin{figure}[t]
\centering
\includegraphics[width=0.46\linewidth]{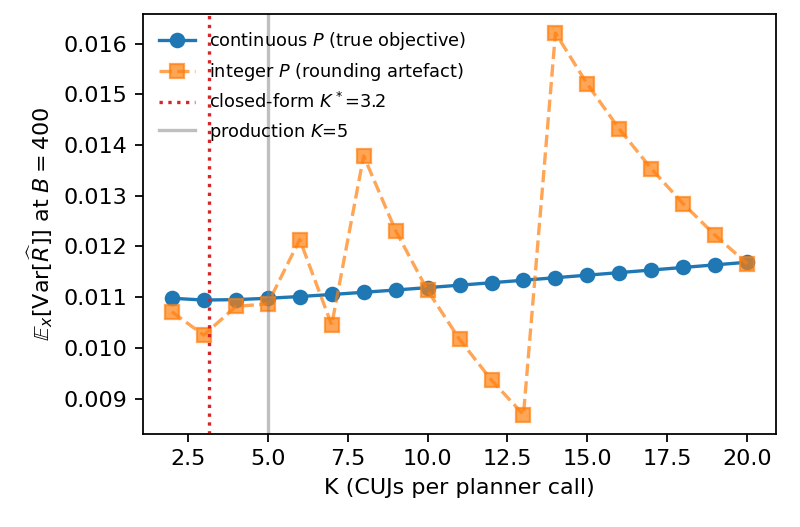}
\hfill
\includegraphics[width=0.46\linewidth]{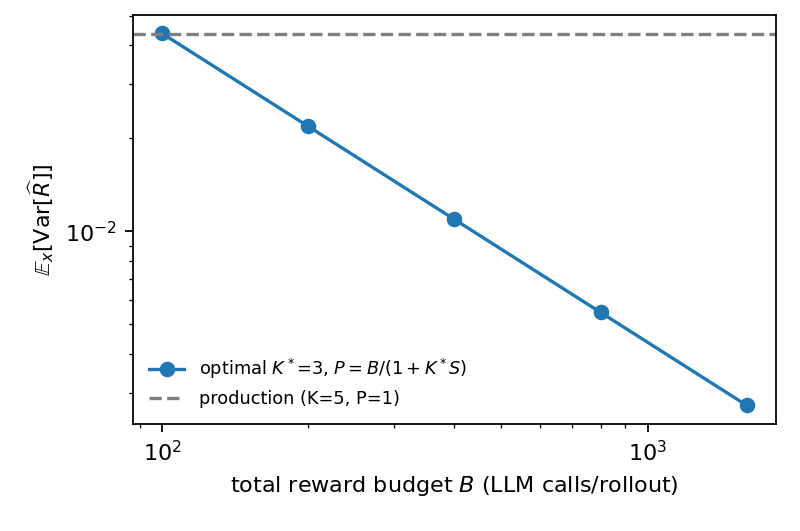}
\caption{At budget $B = 400$ (left), variance changes little for
$2 \le K \le 9$. Rounding the number of plans $P$ produces the apparent
minimum near $K = 13$. At fixed $K$ (right), variance scales as $1/B$.}
\label{fig:allocation}
\end{figure}

The size of the correction depends on how we measure cost. Counting calls
assigns the planner only one of $K+1$ calls, although it reads the full source,
generates structured JSON and delays every executor call. At $K=4$, the
hierarchical reward used $5337$ tokens per draw versus $3227$ for the ensemble
(Appendix~\ref{app:secondary-detail}). Higher planner costs favour larger $K$
because more journeys share each plan. Rounding $P$ can also create apparent
minima in a budget sweep (Figure~\ref{fig:allocation}).

At fixed $K$, doubling the number of plans doubles the budget and halves the
variance. If both exponents exceed one, as in the fixed-pool experiment, the
optimal variance can fall faster than $1/B$ as $K$ grows with the budget.
For a live planner, the choice of $K$ and $P$ depends on the measured
exponents, costs, and number of distinct journeys the task supports.

\Needspace{18\baselineskip}
\subsection{Estimation of variance components and scaling exponents}
\label{sec:probe}
The variance decomposition leaves the deployment-specific quantities
$\sigma^2_{\text{plan}}$, $\sigma^2_{\text{exec}}$, and the scaling
exponent $\alpha$ as the only free parameters. We release a probe tool
that estimates them from a nested design of $N$
artefacts $\times$ $P$ plans $\times$ $E$ executor replications (the same
ANOVA estimator evaluated in
Appendix~\ref{app:variance-ci}, pooled across artefacts before flooring at zero), then
estimates $\alpha$ by repeating at two values of $K$ and selects the appropriate branch of
Proposition~\ref{prop:allocation}. On the calibrated simulator ($N = 50$,
$P = 10$, $E = 6$, 8 oracle seeds) the probe recovers
$\widehat{\sigma}^2_{\text{plan}} = 0.0011 \pm 0.0006$ (compared with $0.0005$
using $400$ plans), $\widehat{\sigma}^2_{\text{exec},0} = 0.21$, and
$\widehat{\alpha} \approx 1$. The probe and the allocation sweep
(Figure~\ref{fig:allocation}) use the same estimator and allocation rule.
When $\widehat\alpha \approx 1$,
variance depends mainly on total budget. In the executor-dominated calibration $\sigma^2_{\text{plan}}$
is negligible. We use one plan ($P = 1$) and allocate additional calls to
distinct journeys. Across the settings tested, repeated execution of the same
journey ($E > 1$) reduced variance least per call (Appendix~\ref{app:allocation}). When the planner contributes most of the variance
(Appendix~\ref{app:real-detail}), the budget can support either more
journeys per plan or more independent plans. If
$\alpha_{\text{plan}}$ is well below one, increasing $P$ directly reduces
the planner contribution even when increasing $K$ has little effect. Throughout, this allocation governs the reward-estimator
variance $\Var[\widehat R]$ (the noise in each scalar reward), which is
distinct from, and upstream of, the policy-gradient batch variance.

\paragraph{Sampling cost.} With $P = 6$ plans and $E = 5$ executions per
journey, $10$--$15$ apps sufficed to identify the larger variance
component on average. Per-app estimates varied across repeated samples
(Appendix~\ref{app:variance-replication}). We recommend repeating the
analysis when the planner temperature, executor model, prompt format,
or app domain changes.

\Needspace{15\baselineskip}
\section{Decomposition of reward variance}
\label{app:variance-full}

\begin{definition}[Computer-use reward oracle]
\label{def:oracle}
A \emph{computer-use reward oracle} is a tuple
$\mathcal{O} = (\plan, \exec, \agg, B)$ that scores a candidate artefact
$x \in \mathcal{X}$ (a generated web app, together with the prompt it was
generated from). For each $x$:
\begin{enumerate}
\item the planner $\plan(\cdot \mid x)$ samples a finite set of
\emph{critical user journeys} $\mathcal{C} = \{c_1, \dots, c_K\}$
with associated weights $w_1, \dots, w_K$ and testability flags
$t_1, \dots, t_K \in \{0,1\}$;
\item the executor $\exec(\cdot \mid c_i, x)$ samples a per-CUJ
score $s_i \in [0,1]$;
\item the aggregator $\agg$ deterministically combines the per-CUJ
information into the reward
\begin{equation}
\Rhat(x) =
\frac{\sum_{i=1}^{K} w_i t_i s_i}
{\sum_{i=1}^{K} w_i t_i}
\quad \text{(with neutral default $r_0$ if $\sum_i w_i t_i = 0$).}
\label{eq:reward}
\end{equation}
\item the total number of LLM calls consumed by scoring one artefact is bounded
above by budget $B$.
\end{enumerate}
\end{definition}

The oracle returns one finite-sample estimate of its latent mean
\begin{equation}
\Rstar(x) = \E_{\mathcal{C} \sim \plan}\!\E_{s_{1:K} \sim \exec}
\left[ \Rhat(x) \mid \mathcal{C} \right].
\end{equation}
The expected reward $\Rstar(x)$ depends on the planner and executor.
Averaging independent draws reduces variance around $\Rstar(x)$ while
leaving the difference $\Rstar(x)-Q(x)$ unchanged.

\Needspace{13\baselineskip}
\begin{proposition}[Variance decomposition]
\label{thm:variance}
Under Assumptions~\ref{assump:exec-indep}--\ref{assump:nonempty}
(no infrastructure failures; $r_0$ imputation absent),
\begin{equation}
\Var[\Rhat(x)]
= \underbrace{\Var_{\mathcal{C}}\!\left[\, \mu(x, \mathcal{C}) \,\right]}_{\sigma^2_{\text{plan}}(x)}
+ \underbrace{\E_{\mathcal{C}}\!\left[\, \nu(x, \mathcal{C}) \,\right]}_{\sigma^2_{\text{exec}}(x)},
\label{eq:variance-decomp}
\end{equation}
where, writing $p_i = \E[s_i \mid c_i, x]$ and $v_i = \Var(s_i \mid c_i, x)$
for the executor's conditional mean and variance on journey $c_i$,
\begin{equation}
\mu(x, \mathcal{C}) = \frac{\sum_i w_i t_i p_i}{\sum_i w_i t_i},
\qquad
\nu(x, \mathcal{C}) = \frac{\sum_i w_i^2 t_i \, v_i}{(\sum_i w_i t_i)^2}.
\end{equation}
A pass/fail executor has $s_i \in \{0,1\}$ and $v_i = p_i(1-p_i)$.
For the graded scores of Definition~\ref{def:oracle}, $v_i \le p_i(1-p_i)$,
so the Bernoulli variance bounds the executor term from above.
\end{proposition}

\Needspace{10\baselineskip}
\begin{assumption}[Conditional independence of executor scores]
Conditional on the plan $\mathcal{C}$, the per-CUJ scores $s_1, \dots,
s_K$ are independent.
\label{assump:exec-indep}
\end{assumption}

\begin{assumption}[Positive total weight of testable journeys]
Every plan the planner returns has $\sum_i w_i t_i > 0$ almost surely, i.e.\ at
least one CUJ with positive importance weight is testable. When the total
weight is zero, the aggregator returns $r_0$ and
Equation~\ref{eq:variance-decomp} does not apply.
\label{assump:nonempty}
\end{assumption}

\begin{remark}[Variance scaling with $K$]
\label{rem:scaling}
Suppose the weights are bounded, $0 < w_{\min} \le w_i \le w_{\max}$ (here
$w_i \in [1,10]$ by construction), and a plan has $K' = \sum_i t_i$ testable
journeys. Then
\begin{equation*}
\nu(x,\mathcal{C}) \le \Big(\frac{w_{\max}}{w_{\min}}\Big)^{2}
\frac{\max_i v_i}{K'}, \qquad \max_i v_i \le \tfrac14,
\end{equation*}
so $\sigma^2_{\text{exec}}(x) = O(1/K)$ whenever $K' \ge cK$ for some $c > 0$.
Untestable journeys are dropped by the aggregator and raise $K$ without lowering
the variance, which is why we report the realised count alongside $K$. This is an
upper bound. The rate is $\Theta(1/K)$ only if, in addition, the mean of the
$v_i$ over testable journeys stays above some $v_{\min} > 0$ as $K$ grows: with
$v_i = 1/K$ the term falls as $1/K^2$, and with every $v_i = 0$ it is zero. The
weight bound is needed. Drawing $w_i$ from a Pareto($1.1$) tail, we measure
$K\sigma^2_{\text{exec}}$ growing from $0.29$ at $K=2$ to $1.69$ at $K=40$, so
the term falls more slowly than $1/K$.

The planner term is positive only if $\mu(x,\mathcal{C})$ differs between plans
the planner returns with positive probability. Heterogeneous $p_i$ are necessary
for this and not sufficient: a deterministic planner, a planner that always
selects every journey, or one whose possible plans share a weighted mean all give
$\sigma^2_{\text{plan}}(x) = 0$. When $p_i \equiv p$ the planner term is zero,
and a pass/fail executor gives $\Var[\Rhat(x)] = p(1-p)\,
\E_{\mathcal{C}}[1/n_{\text{eff}}]$ with $n_{\text{eff}} = (\sum_i w_i t_i)^2 /
\sum_i w_i^2 t_i$. This is $p(1-p)/K$ for equal weights with every journey
testable, and an upper bound for graded scores. The ratio of the two terms sets
the allocation (Section~\ref{sec:allocation}).
\end{remark}

\begin{remark}[Infrastructure failures]
\label{rem:infra}
With i.i.d.\ infrastructure failures at rate $\rho$ whose scores are
imputed to a neutral default $r_0$, the per-CUJ score
becomes $Y_i = (1-A_i)B_i + A_i r_0$ with $A_i \sim
\mathrm{Bernoulli}(\rho)$. The same decomposition holds with $p_i$
replaced by $(1-\rho)p_i + \rho r_0$ in $\mu$ and the per-CUJ variance in
$\nu$ replaced by $(1-\rho)v_i + \rho(1-\rho)(r_0 - p_i)^2$, which is
$(1-\rho)p_i(1-p_i) + \rho(1-\rho)(r_0 - p_i)^2$ for a pass/fail executor. We
prove this form in Appendix~\ref{app:proofs}; the simulator, whose executor is
pass/fail, uses it throughout.
\end{remark}

\noindent For estimates from independent samples, see
Appendices~\ref{app:real-detail} and~\ref{app:variance-ci}.
Appendix~\ref{app:variance-replication} examines reproducibility across blocks.

\Needspace{9\baselineskip}
\section{Budget allocation for planning and execution}
\label{app:allocation}
\label{sec:allocation}

\paragraph{Repeated execution.} In addition to the number of journeys per plan
$K$ and the number of plans $P$, we varied the number of executions $E$ per
journey. We explored $60$ configurations under the
cost model $B = P\,(c_{\text{plan}} + K E\, c_{\text{exec}})$. Variance falls
with total budget at exponent $-1.26$, but budget explains under half the
variation across configurations ($R^2 = 0.43$). At fixed budget the per-axis
exponents are $3.07 \pm 1.09$ for $K$, $1.57 \pm 0.93$ for $P$, and
$0.26 \pm 0.39$ for $E$, based on $15$--$16$ comparisons per exponent.
The estimate for $E$ is consistent with zero. At matched budget, $E = 1$
yielded lower variance than $E \ge 3$ in $4$ of $5$ comparisons. Repeating
executions reduced variance least per call. This analysis holds the number
of policy rollouts per prompt fixed.

\begin{figure}[t]
\centering
\includegraphics[width=0.46\linewidth]{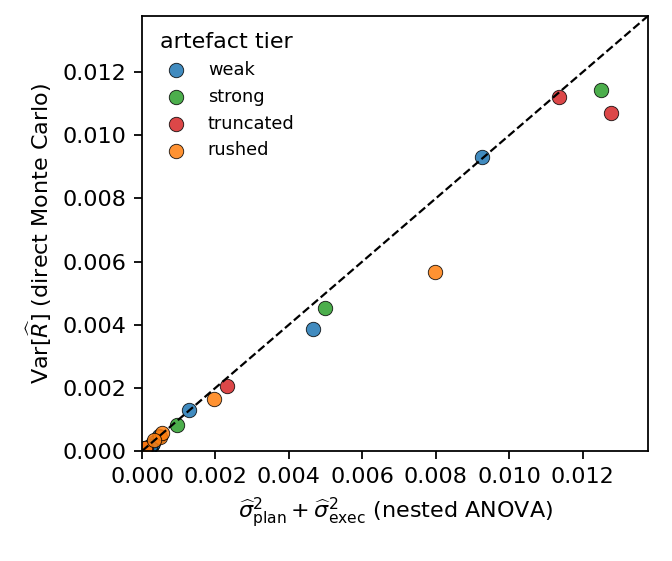}
\hfill
\includegraphics[width=0.46\linewidth]{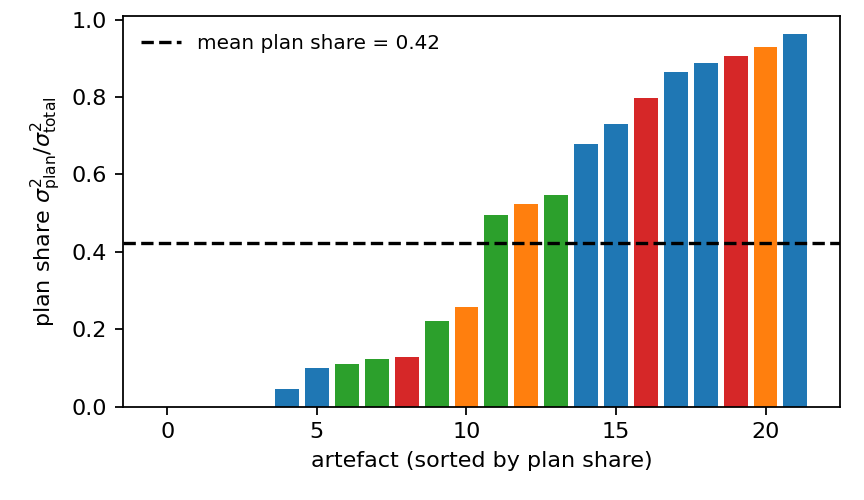}
\caption{Variance of the source-grounded reward on $22$ apps
($6$ plans, $5$ executions per plan). Left, nested ANOVA and Monte Carlo
use the same draws ($r = 0.993$). With independent draws on $27$ apps,
Pearson's $r$ is $0.25$ and Spearman's $\rho$ is $0.63$
(Appendix~\ref{app:variance-ci}). Right, the planner accounts for $42\%$
of variance on average.}
\label{fig:real-variance}
\end{figure}

\paragraph{Planner variance across evaluators.}
For the source-based reward, the planner accounts for $42\%$ of variance
on average (median $38\%$, Figure~\ref{fig:real-variance}). The ratio of
executor to planner variance is thus close to $1{:}1$, compared with
$25{:}1$ in the simulator. At temperature $0.9$, the planner selects
different journeys across calls. Independent plans ($P > 1$) therefore
reduce more variance than the simulator predicted. The planner contribution
is larger still for browser-based evaluation (Appendix~\ref{app:real-detail}).

Given total budget $B$ LLM calls per rollout, the simplest configuration fixes
$K = 5$ CUJs and $P = 1$ planner call. We solve for $(K, P)$ minimising the
variance of the $P$-replicate estimator. We model the executor term as
$\sigma^2_{\text{exec}}(K) = b_0/K$, its rate when weights and per-journey
variances are bounded as in Remark~\ref{rem:scaling}. The planner
term may also depend on $K$: if a plan averages $K$ near-independently
sampled CUJs, the variability of the plan-conditional mean falls, and we
write $\sigma^2_{\text{plan}}(K) = a_0/K^{\alpha}$. In both simulated planner settings,
$\alpha \approx 1$ (Figure~\ref{fig:aK}). Subsampling a fixed pool of
journeys gave a steeper planner exponent of $2.54$, partly because larger
subsets overlap more (Appendix~\ref{app:real-aK}). When the planner generated
fresh plans at each $K$, the estimates were much less precise
($\alpha_{\text{plan}} = 0.16 \pm 0.72$,
$\alpha_{\text{exec}} = 0.80 \pm 0.53$, Appendix~\ref{sec:kscaling}).

The allocation analysis assumes a fixed target $\Rstar$. Increasing $K$
may change which features the planner tests and hence the expected reward.

With
per-call costs $c_{\text{plan}}$ (a planner draw) and $c_{\text{exec}}$
(executing one CUJ), the estimator has variance $V(K,P) = \tfrac1P(a_0/K^\alpha
+ b_0/K)$ and cost $C(K,P) = P(c_{\text{plan}} + K c_{\text{exec}})$.

\begin{proposition}[Optimal allocation under power-law scaling]
\label{prop:allocation}
Under the budget constraint $C(K,P) = B$, substituting
$P = B/(c_{\text{plan}} + K c_{\text{exec}})$ gives
\[
V(K) = \frac{c_{\text{plan}} + K c_{\text{exec}}}{B}
       \bigl(a_0 K^{-\alpha_p} + b_0 K^{-\alpha_e}\bigr),
\]
where $\alpha_p$ and $\alpha_e$ are the planner and executor exponents.
\begin{itemize}
\item \textbf{If $\alpha_p = 0$, $\alpha_e = 1$} (planner variance independent of
$K$): $K^{\star} = \sqrt{b_0\,c_{\text{plan}} / (a_0\,c_{\text{exec}})}$ and
$P^{\star} = B/(c_{\text{plan}} + K^{\star} c_{\text{exec}})$.
\item \textbf{If $\alpha_p = \alpha_e = 1$}, then
$V(K) = \tfrac{a_0 + b_0}{B}\bigl(\tfrac{c_{\text{plan}}}{K} +
c_{\text{exec}}\bigr)$. This decreases strictly in $K$ toward the floor
$(a_0+b_0)c_{\text{exec}}/B$, so the optimum is the largest feasible $K$ with
$P^{\star} = 1$, and the gain from raising $K$ is
$c_{\text{plan}}/(K c_{\text{exec}})$ in relative terms.
\item \textbf{If $\alpha_p = \alpha_e = \alpha < 1$}: the continuous relaxation
has its stationary point at
$K^{\star} = \alpha\,c_{\text{plan}} / \bigl((1-\alpha)\,c_{\text{exec}}\bigr)$,
with the remaining budget allocated to $P$. For integer $K,P$ with
$P \ge 1$, we restrict $K^\star$ to the feasible range
$1 \le K \le (B - c_{\text{plan}})/c_{\text{exec}}$ and round it.
If the stationary point exceeds the upper bound, the optimum is the
largest feasible $K$ with $P = 1$.
\item \textbf{If the exponents differ}, the optimum can be interior even when one
exponent exceeds $1$, and a boundary optimum remains possible depending on the
constants. An interior $K^{\star}$ solves
$\alpha_p a_0 c_{\text{plan}} K^{-\alpha_p} + \alpha_e b_0 c_{\text{plan}}
K^{-\alpha_e} = (1-\alpha_p) a_0 c_{\text{exec}} K^{1-\alpha_p} +
(1-\alpha_e) b_0 c_{\text{exec}} K^{1-\alpha_e}$ numerically.
\end{itemize}
Thus $\alpha_p, \alpha_e \ge 1$ guarantees that the largest feasible $K$
with $P = 1$ is optimal. Otherwise the optimum depends on the costs,
variance components, and feasible range of $K$.
\end{proposition}

\Needspace{13\baselineskip}
\begin{proof}
Differentiating the displayed $V(K)$ in $K$,
\[
B\,\frac{\mathrm{d}V}{\mathrm{d}K} =
-\alpha_p a_0 c_{\text{plan}} K^{-\alpha_p-1}
-\alpha_e b_0 c_{\text{plan}} K^{-\alpha_e-1}
+(1-\alpha_p) a_0 c_{\text{exec}} K^{-\alpha_p}
+(1-\alpha_e) b_0 c_{\text{exec}} K^{-\alpha_e}.
\]
When both exponents are at least $1$ every term is non-positive, so $V$ is
monotone decreasing and the optimum is the largest feasible $K$. When both equal
a common $\alpha < 1$ the expression factors as $(a_0+b_0)K^{-\alpha-1}
\bigl((1-\alpha)c_{\text{exec}}K - \alpha c_{\text{plan}}\bigr)$, whose unique
root is the stated $K^{\star}$. Setting $\alpha_p = 0$, $\alpha_e = 1$ recovers
the first branch. We verified each branch against a brute-force minimisation of
the unsimplified $V(K)$ over randomly drawn $(a_0, b_0, \alpha_p, \alpha_e,
c_{\text{plan}}, c_{\text{exec}})$, and the analytic derivative against a
numerical one (maximum relative error $6 \times 10^{-7}$).
\end{proof}

\Needspace{6\baselineskip}
In the simulator, both exponents are close to one. At fixed budget,
variance then depends mainly on the total number of journeys $KP$,
with a small advantage for larger $K$ because more journeys share the
planner cost $c_{\text{plan}}$ (Figure~\ref{fig:allocation}).
The live estimates are consistent with several allocations.
For planners whose between-plan variance is constant in $K$, the
$\alpha_p = 0$ case applies. Appendix~\ref{sec:probe} describes how to
estimate the exponents.

\Needspace{9\baselineskip}
\section{Simulation experiments}
\label{sec:cpu-experiments}

\subsection{Calibration targets}
We calibrated the simulator to a per-journey pass rate of $0.75$, an
infrastructure failure rate of $6\%$, $3$--$5$ journeys per plan, and a mean
Jaccard similarity of $0.55$ between plans. The number of executor steps
follows a Poisson distribution with mean $12$. The simulator runs at
approximately $10{,}000$ rollouts per second on one CPU core.

\Needspace{11\baselineskip}
\subsection{Monte Carlo validation}
\begin{figure}[t]
\centering
\includegraphics[width=0.46\linewidth]{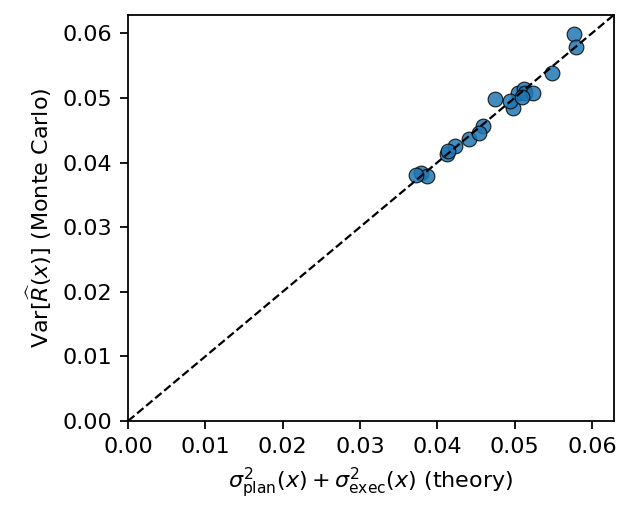}
\hfill
\includegraphics[width=0.46\linewidth]{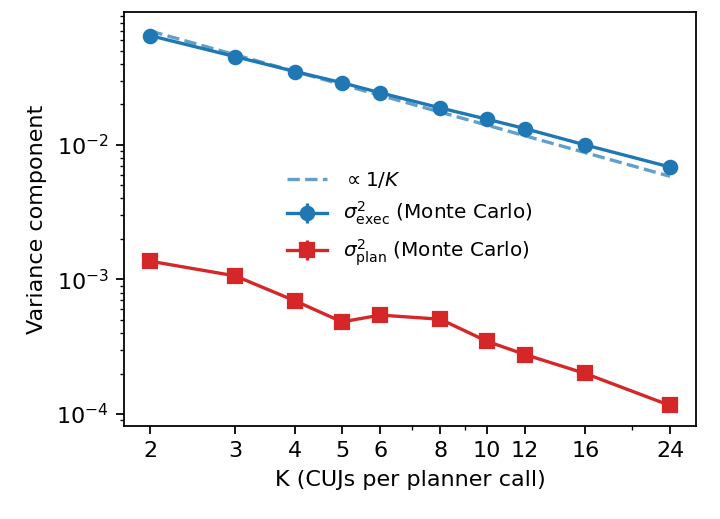}
\caption{Predicted and Monte Carlo variances differ by $0.2\%$ on
average across $20$ simulated apps ($r = 0.986$, left). Executor variance
dominates and scales approximately as $1/K$ (log--log slope $-0.98$, right).}
\label{fig:variance-decomp}
\end{figure}

We sample 20 random artefacts from the calibrated population, draw 400
planner samples per artefact, and 8 executor draws per plan. For each
artefact we compute the analytic decomposition
$\sigma^2_{\text{plan}}(x) + \sigma^2_{\text{exec}}(x)$ from
Proposition~\ref{thm:variance} and compare to the empirical
$\mathrm{Var}[\widehat{R}(x)]$ from the 3200 Monte Carlo samples. The estimates
have a Pearson correlation of $0.986$ and differ by $0.2\%$ on average
(theory $0.0474$ vs.\ Monte Carlo $0.0473$, Figure~\ref{fig:variance-decomp}).

At the common setting $K = 5$, the
planner share $\sigma^2_{\text{plan}} / (\sigma^2_{\text{plan}} +
\sigma^2_{\text{exec}})$ is $3.7\%$ on average across artefacts in the
calibrated simulator: executor noise dominates planner noise $\approx
25{:}1$. For the code-based judge, the
planner accounts for $42\%$ of variance (Figure~\ref{fig:real-variance}).

\Needspace{14\baselineskip}
\section{Execution environment and isolation}
\label{app:safety}

Each journey runs on a fresh page in headless Chromium. The harness loads
the app from memory, records and dismisses modal dialogs, and closes the
page after the journey. Each render has a time limit. Chromium runs in a
separate process group so the harness can terminate the browser and its
child processes together on timeout.

The experimental environment allowed outbound network access and imposed
no OS sandbox, filesystem restrictions, or per-render memory limits.
For deployment, we recommend a network-isolated container per render with
OS sandboxing and CPU and memory limits. Remote scripts appeared in
$6.5\%$ of apps from the untrained model and $2.3\%$ from the browser-trained
policies. Reproducing these evaluations in an isolated environment
requires local copies of those dependencies or an approved mirror.

\Needspace{19\baselineskip}
\section{Proofs}
\label{app:proofs}

\paragraph{Proposition~\ref{thm:variance} with infrastructure failures.} For a fixed plan $\mathcal{C}$, with
$S = \sum_i w_i t_i$ deterministic given $\mathcal{C}$, the aggregator
$\Rhat = S^{-1}\sum_i w_i t_i s_i$ has conditional mean
$S^{-1}\sum_i w_i t_i p_i = \mu$ and, by Assumption~\ref{assump:exec-indep},
conditional variance $S^{-2}\sum_i w_i^2 t_i v_i = \nu$ for any score
distribution on $[0,1]$; total variance then gives
Eq.~\eqref{eq:variance-decomp}. For $s_i \in [0,1]$ with mean $p_i$,
$\E[s_i^2] \le \E[s_i] = p_i$, so $v_i \le p_i(1-p_i)$ with equality exactly in
the pass/fail case. We now prove the version of Remark~\ref{rem:infra}, stated
for a pass/fail executor as the simulator uses it; the main-text
statement is the special case $\rho = 0$. For a fixed plan $\mathcal{C}$,
the per-CUJ scores $Y_i = (1-A_i) B_i + A_i r_0$ are independent across $i$
(Assumption~\ref{assump:exec-indep}) with $A_i \sim
\mathrm{Bernoulli}(\rho)$ the infrastructure-failure indicator and $B_i
\sim \mathrm{Bernoulli}(p_i)$. A direct calculation gives
$\E[Y_i] = (1-\rho) p_i + \rho r_0$ and
$\Var[Y_i] = (1-\rho) p_i (1-p_i) + \rho(1-\rho)(r_0 - p_i)^2$. With
$S = \sum_i w_i t_i$ deterministic given $\mathcal{C}$, the aggregator
$\Rhat = (\sum_i w_i t_i Y_i)/S$ has conditional mean
$\widetilde{\mu}(x,\mathcal{C}) = S^{-1}\sum_i w_i t_i \E[Y_i]$ and
conditional variance $\widetilde{\nu}(x,\mathcal{C}) = S^{-2}\sum_i w_i^2
t_i \Var[Y_i]$ (using independence). Setting $\rho = 0$ recovers the
main-text $\mu, \nu$. Applying the law of total variance to the
plan-conditional distribution gives $\Var[\Rhat] =
\Var_{\mathcal{C}}[\widetilde{\mu}] + \E_{\mathcal{C}}[\widetilde{\nu}]$,
i.e.\ Eq.~\eqref{eq:variance-decomp} with the $\rho$-dependent moments.
$\hfill\square$

The proof of Proposition~\ref{prop:allocation} appears in
Appendix~\ref{sec:allocation}.

\section{Sampling distributions}
\label{app:simulator}
The full simulator is released with our code. Key
modelling choices: artefacts are sampled with positive cross-feature
correlation $\rho_{\text{feat}} = 0.4$ around a latent global skill draw
from $\mathrm{Beta}(5,1)$. The planner uses Gumbel top-$K$ selection over
feature-salience logits at temperature $T = 0.05$. The executor returns
$\mathrm{Bernoulli}(q_m (1 - d_m))$ for the artefact's feature quality
$q_m$ and feature difficulty $d_m$. Infrastructure failures fire at i.i.d.\
rate $\rho = 0.06$; failed CUJs are imputed to the neutral default in the
importance-weighted aggregator.

\section{Training and evaluation protocol}
\label{app:real-hp}

\paragraph{Model and optimiser.} We used \texttt{Qwen2.5-0.5B-Instruct}
and \texttt{Qwen2.5-7B-Instruct} with the same LoRA configuration
($r = 16$, $\alpha = 2r = 32$, dropout $0$). We applied LoRA to
\texttt{q\_proj} and \texttt{v\_proj}. The training code checks the
target set against the loaded modules and stops if no target matches.
We use AdamW
with a fixed learning rate of $10^{-4}$ over trainable parameters and a
group size of $G = 6$ rollouts per prompt. Gradients accumulate within
each group.

\paragraph{GRPO objective and reference penalty.} Group-relative advantages: rewards within a prompt's
group are centred and scaled by their standard deviation, so an all-equal group
contributes no gradient. The per-rollout loss is
$-A_g \cdot \bar\ell_g + \beta\,\widehat{\mathrm{KL}}_g$, where $\bar\ell_g$ is
the mean per-token log-probability of the generated sequence under the policy,
$\widehat{\mathrm{KL}}_g$ is the mean per-token difference between policy and
reference log-probabilities, and the reference is the same model with the LoRA
adapter disabled. The coefficient is $\beta = 0.05$ throughout.

For a fixed reference and a sampled sequence $y$ of length $T(y)$, the
gradient of the sampled term is $T(y)^{-1}\nabla\log\pi(y)$. Under
untruncated sampling, its expectation is $\nabla\,\E_\pi[1/T]$. This
vanishes for fixed-length outputs. With variable lengths, gradient
descent on this term favours longer sequences. Nucleus sampling adds a
truncation term that can yield a nonzero expectation even at fixed
length. Exact enumeration on a small tabular autoregressive policy
verified both identities to $10^{-15}$.

The sampled gradient is independent of the reference logits. The original
browser runs and all nine control runs used this term. The control policies
retained scripts, while the browser policies generated shorter outputs.
In the exact-KL experiments (Appendix~\ref{app:exactkl}), we differentiated
the per-token KL computed from the policy and reference logits.

We normalised sequence log-probabilities by length. Each rollout contributes
to one on-policy update, where the probability ratio is one. We used no
PPO-style ratio clipping.

\paragraph{Decoding settings.} Rollouts are sampled at temperature $1.0$ and held-out
evaluations at $0.7$, both with $\text{top-}p = 0.95$, up to $1280$ new tokens,
chat template applied with a
generation prompt. Generations that hit the token cap mid-artefact are kept and
scored on what was produced rather than discarded, and generations consisting of
an unclosed reasoning block with no artefact are treated as non-viable.

\paragraph{Reward computation.} Every LLM on the reward side of the arm comparisons is
\texttt{claude-haiku-4.5}, and decoding is set per component. The source-grounded
hierarchical judge samples its planner at temperature $0.9$ with up to $1600$
tokens and $K = 4$ journeys, and each executor call at $0.7$ with up to $400$
tokens; the holistic ensemble issues four independent judgements at $0.3$ with up
to $200$ tokens each and no planner call; the single judge is one such
judgement. In every LLM-scored arm, a rollout's training reward is the mean of
two independent draws of the whole reward (a fresh plan and fresh executor calls
for the hierarchical judge, four fresh judgements for the ensemble), so the
per-draw costs reported in Section~\ref{sec:secondary} double for both arms alike.
The DOM arm is a static no-LLM heuristic; the browser arms render and drive the
app. In the repaired browser reward of Section~\ref{sec:retrain}, a journey's
trajectory credit is $c\,(0.5 + 0.5 f)$ less $0.1$ per console error (at most
$0.3$), clipped to $[0, 1]$; it is averaged with the trace judge's score, which
counts $0$ if the call fails, and on the first two journeys the planner lists the
result is replaced by the screenshot judge's score when that is lower. A failed
screenshot call leaves the average in place, and an app for which the planner
returns no journey scores $0$. The original browser reward of the runs in
Section~\ref{sec:payoff} differs in three places: its trajectory credit is
$0.4\,f + 0.6\,c$ minus the same console-error penalty, averaged with the trace
judge in the same way; it has no screenshot judge; and it runs journeys with the
original executor. In both, an app's reward is the importance-weighted mean of
its journeys' scores. An app scores $0$ if it fails to render, or if it renders
with no control, no drawing surface, and no visible text. The planner sees the
app's source and rendered inventory but not the prompt.

Before any LLM call, the hierarchical, single-judge, and ensemble rewards apply
the same static viability gate: an output with no interactive control and fewer
than $15$ characters of visible body text scores $0$. Past the gate, the
hierarchical judge's aggregate falls back to the neutral default $r_0 = 0.8$ when
the plan is empty or no journey returns a parseable score, and a holistic
judgement that fails to parse also counts $0.8$. We measured how often these
fallbacks fire by replaying the training-time reward code on held-out
generations ($72$ apps per policy, two draws each, rate-limited calls excluded).
The plan was never empty. The hierarchical judge fell back because no executor
reply parsed in $11$ of $393$ draws ($2.8\%$) on its own three policies, $1$ of
$409$ on the ensemble's, and $5$ of $136$ on the untrained model's; the ensemble
fell back in none of $1200$ draws. The browser reward and the code-reading
panel in Table~\ref{tab:cost-value} use $r_0 = 0$. Post-training
comparisons used no $0.8$ fallback. The frozen suites
leave apps with no engaged journey unscored, and the exact-answer tests
use deterministic checks.

\paragraph{Evaluation schedule.} Held-out prompts are disjoint from training
prompts and fixed before training. Held-out reward during training uses $4$
generations per prompt with $2$ reward draws each, evaluated every $30$ steps and
at the final step ($20$ for the $14$ source-grounded runs of
Figure~\ref{fig:e2e-learning}). We evaluated the final adapters from each
run. For the fixed-suite comparison, we interleaved conditions, seeds,
prompts, and generations in one random order.

\paragraph{Scoring exclusions.} We excluded attempts that returned no trace
as infrastructure failures and recorded counts by generation and rates by
condition. An app that produced a trace but failed every engaged journey
scored zero. The patched evaluation excluded journeys in which no step
matched a target. This affected $9.0\%$ of journeys for untrained apps and
$5.3\%$ for trained apps. The estimated difference was $+0.004$
($p = 0.55$) when these journeys scored zero and $-0.008$ ($p = 0.18$)
under the final rule.

\paragraph{Units of analysis.} The primary analysis uses independent
training runs as observations and compares conditions with unpaired
tests. The prompt-level analysis pairs the mean scores for each prompt
across conditions.

\section{Simulation parameters and budgets}
\label{app:hp}

\paragraph{Simulator parameters.} We used $M = 50$ features and planner
temperature $T = 0.05$. We sampled salience from $\mathrm{Beta}(3, 8)$,
difficulty from $\mathrm{Beta}(0.4, 4.0)$, quality from $\mathrm{Beta}(5, 1)$,
and weights from $\mathrm{Beta}(4, 2)$ rescaled to $[1, 10]$. We set the
infrastructure failure rate to $\rho = 0.06$ and the per-plan untestable
rate to $0.05$. The simulated
per-journey pass rate was $0.71$, the infrastructure failure rate was
$0.060$, and the mean Jaccard similarity between plans was $0.52$.

\Needspace{8\baselineskip}
\paragraph{Computational cost.}
\begin{itemize}
\item Variance decomposition used $20$ apps, $400$ plans per app, and $8$
executor draws per plan ($64{,}000$ oracle calls, $52$\,s on one CPU core).
\item Budget allocation used $24$ apps and eight $(K,P)$ configurations at
$B \approx 400$ with $120$ repetitions, plus a sweep over five budgets and
five values of $K$ with $60$ repetitions ($14$ minutes in total).
\end{itemize}

\Needspace{16\baselineskip}
\section{Validation with independent reward samples}
\label{app:real-detail}
\label{sec:real}

\paragraph{Residual correlations across journeys.}
Proposition~\ref{thm:variance} assumes independent executor scores
conditional on the plan. Correlated errors across journeys contribute
covariance terms to the executor variance. We executed each journey
$E = 10$ times and subtracted its sample mean from each score.
Across $87$ pairs of journeys from $23$ apps spanning four quality tiers,
the mean residual correlation was $\bar\rho = -0.04$ (unadjusted interval
$[-0.11, +0.03]$).

Pairs within an app can share journeys. We adjusted the standard error
for clustering by app using the square root of the design effect
$1 + (\bar m - 1)\,\mathrm{ICC}$, with $\bar m = 3.8$ pairs per app.
The moment estimate of the intraclass correlation
($\mathrm{ICC} \approx 0.37$) gave a multiplier of $1.43$ and an interval
of $[-0.14, +0.06]$. Under perfect within-app correlation
($\mathrm{ICC} = 1$), the multiplier was $1.94$ and the interval was
$[-0.18, +0.10]$.

Both intervals include zero. At $K = 5$, a correlation of $+0.10$ would
increase the executor variance term by approximately $40\%$, while negative
correlations would reduce it. The mean absolute correlation was $0.27$
(clustered $95\%$ CI $[0.19, 0.37]$), matching the expected value of
$0.27$ for ten independent paired observations. More executions per journey
would improve the precision of the covariance estimates.

\paragraph{Browser observations.} We rendered each app in headless
Chromium and recorded DOM text, interactive elements, console errors, and
the effects of clicking each button. The planner and executor evaluated
the app from these observations.

\paragraph{Independent Monte Carlo estimates.} For each app, we estimated
$\sigma^2_{\text{plan}}$ and $\sigma^2_{\text{exec}}$ by nested ANOVA
using $P = 5$ plans and $E = 4$ executions per plan. We compared their sum
(Proposition~\ref{thm:variance}) with a direct estimate of $\Var[\widehat R]$
from $12$ independent oracle draws.

Across $30$ apps, the correlations between the estimates were $0.82$
(Pearson) and $0.66$ (Spearman), compared with approximately $1.0$ when
both estimates used the same draws. The executor credited a journey only when the
rendered interaction confirmed its outcome. Mean reward ranged from $0.24$ to $0.43$
across quality tiers. The planner's share of variance averaged $0.53$
across apps (median $0.68$, ratio of summed variances $0.71$).

\section{Accuracy and robustness of variance estimates}
\label{app:variance-ci}
We compare nested ANOVA with direct Monte Carlo estimates using absolute
errors, bootstrap confidence intervals ($2000$ seeded resamples), and
sensitivity to outliers and zero-variance apps.

\paragraph{Source-based reward.} Of $27$ apps, $5$ had zero variance.
For the remaining $22$, the nested-ANOVA total agrees with the same-draw direct-MC
total at Pearson $0.993$ ($95\%$ CI $[0.98, 1.00]$) and Spearman
$0.994$ ($[0.95, 1.00]$). The mean absolute error was
$3.6\times10^{-4}$ ($11\%$ of the mean variance), and the median relative
error was $12\%$. Including the $5$ zero-variance apps gave a Pearson
correlation of $0.993$. Leave-one-out correlations ranged from $0.991$
to $0.996$. The bootstrap means were
$\sigma^2_{\text{plan}} = 1.9\,[0.7, 3.4]\times10^{-3}$ and
$\sigma^2_{\text{exec}} = 1.4\,[0.5, 2.5]\times10^{-3}$.

\Needspace{11\baselineskip}
\paragraph{Browser-based rewards.} On $30$ apps, the browser reward based on a
single rendered state agreed most closely with the independent Monte Carlo
estimates (Pearson $0.82$,
Spearman $0.66$). Correlation with the same-draw estimate was $\approx 1.0$. The multi-step browser-driving
executor gives Spearman $0.68$ (Pearson $0.40$, $n = 30$) and the code-grounded
judge Spearman $0.63$ (Pearson $0.25$, $n = 27$), the linear correlation
falling with the per-app variance as the judge becomes more deterministic,
while the rank correlation stays consistent ($0.63$--$0.68$). Component means
for the multi-step browser-driving executor, a different reward and app set from
the single-rendered-state shares above:
$\sigma^2_{\text{plan}} = 2.1\,[0.7, 4.0]\times10^{-2}$ and
$\sigma^2_{\text{exec}} = 2.4\,[1.3, 3.6]\times10^{-3}$.

\Needspace{28\baselineskip}
\section{Reward variance by journey count}
\label{app:real-aK}
We repeated the simulation analysis in Figure~\ref{fig:aK} with an LLM judge
to estimate how planner and executor variance depend on $K$. These estimates
inform the budget allocation in Appendix~\ref{sec:allocation}.

\paragraph{Fixed-pool subsampling.} On apps with few distinct interactions,
large journey budgets can produce incomplete or repetitive plans. To vary
$K$ while holding the available journeys fixed, we built a pool for each
of $18$ generated apps from two planner draws at $T = 0.9$ (up to six
journeys each). Deduplicating by name yielded about $8$--$10$ journeys per
app. We executed each journey $E = 5$ times at $T = 0.7$.

For each $K \in \{2,3,4,5\}$, we sampled $P = 8$ random subsets of size
$K$, aggregated the scores for each subset and replicate to $R(s,e)$, and
estimated the variance components by nested ANOVA. We reused execution
results across subsets and values of $K$. Overlapping subsets therefore
share observations. Treating them as independent biases the between-plan
variance estimate downwards, particularly at larger $K$.

\begin{figure}[H]
\centering
\includegraphics[width=0.52\linewidth]{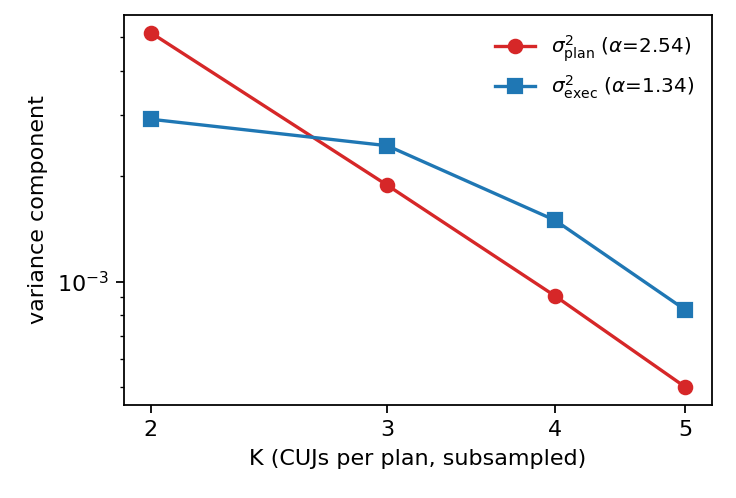}
\caption{Subsampling fixed journey pools for $18$ apps gives scaling
exponents $\alpha_{\text{plan}} = 2.54$ and $\alpha_{\text{exec}} = 1.34$.
The finite pool inflates the planner exponent.}
\label{fig:real-aK}
\end{figure}

Both components fall monotonically with $K$
(Figure~\ref{fig:real-aK}): $\sigma^2_{\text{plan}}$ drops from $0.0052$ at
$K = 2$ to $0.0005$ at $K = 5$, and $\sigma^2_{\text{exec}}$ from $0.0029$ to
$0.0008$. Power-law fits give $\alpha_{\text{exec}} = 1.34$ and
$\alpha_{\text{plan}} = 2.54$. The planner exponent is steeper than in simulation
because larger subsets of a finite pool overlap more, causing their
conditional means to converge.

\Needspace{10\baselineskip}
\paragraph{Budget allocation.} Under fixed-pool subsampling, planner variance
falls at least as fast as executor variance. Expanding the objective of
Proposition~\ref{prop:allocation} gives
\[
B\,V(K) = a_0 c_{\text{plan}} K^{-\alpha_p} + b_0 c_{\text{plan}} K^{-\alpha_e}
+ a_0 c_{\text{exec}} K^{1-\alpha_p} + b_0 c_{\text{exec}} K^{1-\alpha_e},
\]
where all four powers of $K$ are negative for $\alpha_p = 2.54$ and
$\alpha_e = 1.34$ ($-2.54$, $-1.34$, $-1.54$, $-0.34$). Thus the largest
feasible $K$ minimises variance for this design. A planner given a smaller
journey budget may reprioritise features, so this result need not hold when
plans are generated independently.

\Needspace{21\baselineskip}
\paragraph{Independent planning at each $K$.} We repeated the experiment
without subsampling. At each
$K \in \{2,3,5,8\}$ we issue $P = 6$ independent planner calls with the journey
budget set to $K$, execute every returned journey $E = 4$ times, and estimate the
components by the same nested ANOVA. The design covers $11$ apps stratified
across the four quality tiers, $43$ usable app-$K$ cells. The planner returned exactly $K$ journeys at every level.

\begin{center}
\begin{tabular}{lcc}
\toprule
design & $\alpha_{\text{plan}}$ & $\alpha_{\text{exec}}$ \\
\midrule
fixed-pool subsampling & $2.54$ & $1.34$ \\
live planner at each $K$ & $0.16$ (s.e.\ $0.72$) & $0.80$ (s.e.\ $0.53$) \\
\bottomrule
\end{tabular}
\end{center}

The live fits ($R^2 = 0.02$ and $0.53$) are consistent with exponents of
both zero and one. The choice between a single plan and multiple plans
therefore remains uncertain for the live planner.

Increasing $K$ may change the features a planner selects and hence
$\E[\Rhat]$. Even with a fixed pool, normalising by the sampled weights
can change $\E[\Rhat]$. For example, two journeys with weights $1$ and $9$
and scores $0$ and $1$ yield an expected reward of $0.5$ at $K = 1$
and $0.9$ at $K = 2$.

For the live planner, $10$ apps had observations at every $K$. Mean reward
at $K = 8$ was $0.014$ below that at $K = 2$ (paired $t = -0.58$,
$p = 0.58$). The difference was negative for $4$ of the $10$ apps.

\end{document}